\pdfoutput=1
\documentclass[11pt,a4paper]{article}
\PassOptionsToPackage{svgnames}{xcolor}
\usepackage{style}
\usepackage[numbers,sort&compress]{natbib}
\usepackage{graphicx,booktabs,amsmath,amsthm,tabularx,array,enumitem,multirow}
\usepackage[font=small,labelfont=bf]{caption}
\usepackage{subcaption}
\graphicspath{{./}{figures/}}

\newcommand{\state}{\mathcal{S}}
\newcommand{\scene}{\mathcal{P}}

\hypersetup{
  pdftitle={WorldScape 3.0: Reality-Grounded Agentic World Models for Open-Ended Interaction},
  pdfauthor={WorldScape Team}
}
\begin{document}

\Cover{
  title={WorldScape 3.0: Reality-Grounded Agentic World Models for Open-Ended Interaction},
  authors={Jianjie Fang$^{1,*}$, Xin Zhang$^{2,*}$, Peizhi Tang$^{2,*}$, Zhiheng Zheng$^{1}$, Zhaolu Wang$^{3}$, Ziyou Wang$^{1}$, Liangwei Qin$^{4,\S}$, Lizhi Sun$^{1}$, Rongze Tang$^{3}$, Yuhao Shi$^{5,\S}$, Jiacheng Xu$^{1}$, Xuyuan Liu$^{1}$, Honglin Zhang$^{1}$, Hongjin Chen$^{3}$, Haisheng Su$^{2}$, Chen Gao$^{1,\dagger}$, Xinlei Chen$^{1}$, Wei Wu$^{2}$, Yong Li$^{1,\dagger}$},
  affils={$^{1}$Tsinghua University \quad $^{2}$Manifold AI \quad $^{3}$Zhongguancun Academy\\[2pt]
  $^{4}$Harbin Institute of Technology \quad $^{5}$Zhejiang University\\[4pt]
  {\small $^{*}$Equal contribution \quad $^{\dagger}$Corresponding authors}\\[2pt]
  {\small $^{\S}$Work done during the internship at Tsinghua University.}},
  abstract={\textbf{Abstract.} Turning a real-world observation or a user instruction into a persistent interactive world requires unifying spatial structure, physical causality, continuous editing, and real-time photorealistic synthesis around a single evolving state. To this end, we introduce \textbf{WorldScape~3.0}, a reality-grounded agentic world modeling framework built upon an executable, versioned, and extensible \emph{white-box scene intermediate representation}. WorldScape~3.0 offers four core capabilities:
  (1)~\textbf{Open-ended agentic world construction.} Starting from a single photograph, a monocular video, natural language, or any open-ended multimodal specification of an imagined world, our \emph{Agentic World Model} leverages foundation multimodal language models augmented with geometric perception and deterministic verification tools to construct, refine, and continuously expand physically grounded 3D worlds as participants explore.
  (2)~\textbf{Live in-process interactive editing.} It enables \emph{in-process interactive editing} while real-time physics and causal neural streaming remain live---unifying versioned state updates, guarded natural-language control, on-the-fly structural articulation, embodied manipulation, and coherent visual re-anchoring without interrupting the simulation.
  (3)~\textbf{Data-aligned real-time neural rendering.} Backed by a multi-source data engine uniting automated 3D engine capture, real-world video-to-3D white-box reconstruction, rigorous multimodal filtering, and evidence-grounded recaptioning, our geometry-conditioned \emph{Render World Model} is distilled into a few-step causal streaming renderer with adaptive KV-cache management, delivering real-time photorealistic synthesis exceeding 30\,FPS.
  (4)~\textbf{Scalable multi-agent interaction and memory.} It scales to multi-agent online interaction through a centralized authoritative simulation paired with parallel per-view neural rendering and a hierarchical structured memory that preserves cross-view coherence.
  Validated in an end-to-end interactive streaming runtime across open-ended, unbounded-horizon multi-reference rollouts and single-photograph world reconstructions, WorldScape~3.0 lays a practical foundation for applications across interactive entertainment, digital content creation, and embodied AI.},
  corr={Chen Gao (\href{mailto:chgao96@gmail.com}{\texttt{chgao96@gmail.com}}), Yong Li (\href{mailto:liyong07@tsinghua.edu.cn}{\texttt{liyong07@tsinghua.edu.cn}})},
  date={December 10, 2026},
  headerlogo={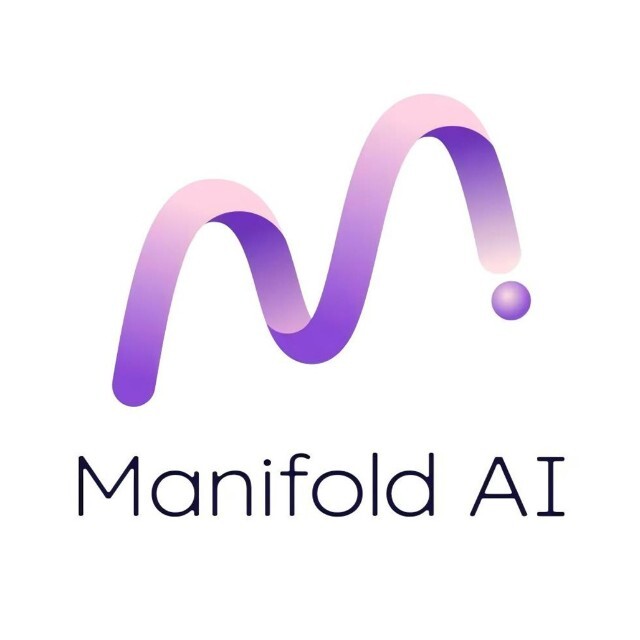},
  headerdate={December 10, 2026}
}

\section{Introduction}
\label{sec:intro}
A photograph of a street records how a place looks from one viewpoint. Turning that photograph into an interactive world introduces a fundamentally different set of requirements: the street needs a persistent metric layout, buildings need traversable spatial extent, and actions need physical consequences that remain coherent as an observer navigates. A participant should be able to enter the reconstructed scene, reshape objects or carve openable doors mid-session, extend the world beyond its original horizon, and revisit what has changed. Multiple participants should be able to inhabit the exact same physical environment concurrently, encountering shared actions and landmarks with consistent visual identity from their own first-person viewpoints. This motivates world models that tightly couple real-world visual evidence and user intent to editable 3D spatial structure, executable physical dynamics, real-time generative rendering, and explicit multi-agent memory~\cite{fang2026worldscapemoe,fang2026iworldbench,li2026worldarena2,su2026worldscapepolicy2}.

\begin{figure}[t]
\centering\includegraphics[width=\linewidth]{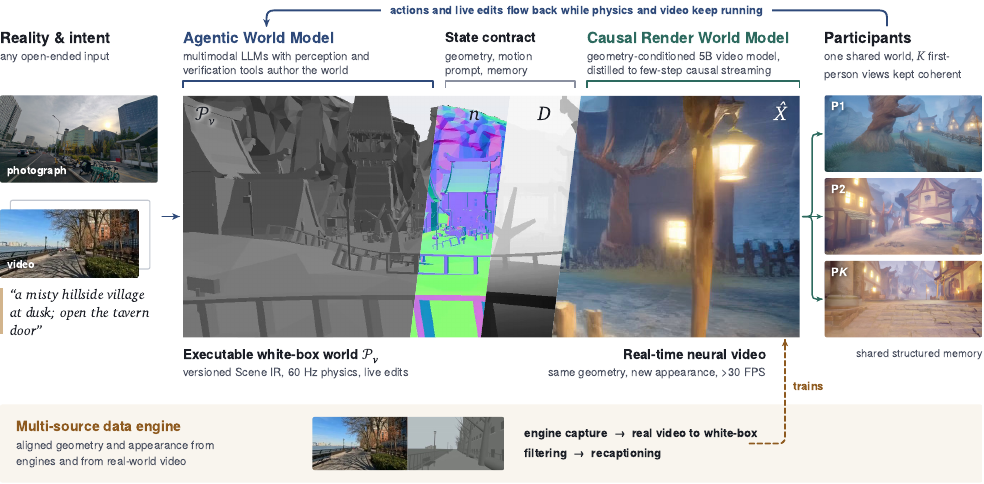}
\caption{\textbf{Architecture of WorldScape~3.0.} Open-ended multimodal inputs drive an Agentic World Model that constructs, repairs, expands, and live-edits a versioned white-box Scene Intermediate Representation (Scene IR) $\scene_v$, while real-time physics streams canonical geometry, motion prompts, and structured memory to a causal neural renderer trained by our multi-source data engine.}
\label{fig:framework}
\end{figure}

Recent agentic and executable world models provide a strong foundation for decoupling structural state from pixel synthesis. Code World Model and CoDeR pair agent-authored executable scenes with generative video renderers~\cite{chen2026cwm,fang2026coder}, while Matrix-Game~4.0 integrates a coding agent, a game harness, and a real-time causal neural renderer~\cite{zhang2026matrixgame4}. AgentGarten demonstrates image-based world construction and multi-agent interaction in shared code worlds~\cite{mirros2026agentgarten}, ChronoAgentic leverages execution traces and physics verification to construct and repair simulations~\cite{wang2026chronoagentic}, and State World Models resolves rule-dependent transitions via a stateful harness~\cite{chan2026stateworld}. Yet bridging from offline single-clip prototypes to open-ended, reality-grounded interactive worlds exposes four tightly coupled bottlenecks: (1)~\emph{data alignment}, as purely synthetic engines lack the open-world appearance diversity of real environments while raw real-world videos lack exact 3D proxy geometry, clean motion continuity, and action-grounded captions; (2)~\emph{continuous in-process editing}, as real users expect to modify geometry, articulate doors or drawers, command embodied characters, and restyle objects live without breaking physics or dropping the neural video stream; (3)~\emph{real-time geometry-faithful synthesis}, as multi-condition video diffusion backbones suffer from severe training and inference bottlenecks that impede low-latency streaming; and (4)~\emph{multi-agent visual coherence}, as sharing raw visual KV caches across viewpoints entangles geometry with camera pose and induces ghosting under novel views.

We introduce \textbf{WorldScape~3.0}, a comprehensive framework for \emph{reality-grounded agentic world modeling for open-ended interaction} that resolves these four bottlenecks around a single authoritative substrate: a versioned, metric, physically executable white-box \emph{Scene Intermediate Representation} (\emph{Scene IR}, $\scene_v$). Constructed from matte-clay primitive hierarchies, silhouette-verified Unreal Engine coarse proxies, continuous heightfield terrain, compound rigid-body colliders, mechanical joints (\texttt{hinge}, \texttt{slider}, \texttt{screw}), inverse-kinematics grasp bindings, reactive event rules, and cross-world portals, this representation unites \emph{reality grounding}, \emph{executable physics}, and \emph{agentic authoring}. Because the executable white-box state governs physical truth while supplying canonical depth, surface normal, and visibility conditions to a learned video renderer, world geometry and behavioral identity persist cleanly across arbitrary photorealistic or stylized visual appearances (Figure~\ref{fig:framework}).

\paragraph{Multi-source reality-grounded data engine.}
To bridge the precision of synthetic simulators with the open-world appearance diversity of real environments, we construct a multi-stage data curation pipeline under a unified camera-space geometric convention (Section~\ref{sec:data-collection}). First, an automated Unreal Engine trajectory pipeline collects synchronized RGB, metric depth, surface normals, clay proxies, per-pixel visibility, and action--collision logs across dozens of interactive environments, totaling tens of millions of frames. Second, an agentic video-to-3D reconstruction pipeline converts tens of thousands of monocular real-world video clips into editable white-box scenes and renders frame-locked source--proxy pairs---together with synthetic trajectories forming a hundred-thousand-scale multi-source clip corpus. Third, a multi-stage filtering pipeline enforces visual quality, temporal continuity, control consistency, and cross-modal geometric alignment while preventing cross-split leakage. Fourth, an evidence-grounded recaptioning framework unifies multi-pass visual--language annotations for real videos with deterministic engine rules that disentangle persistent layout, subject motion, camera motion, and visible interactions.

\paragraph{Agentic World Model and live in-process editing.}
WorldScape~3.0 treats world creation not as a one-shot offline compile step, but as a continuous, revisioned agentic loop (Section~\ref{sec:agentic-wm}). Starting from a single photograph, a monocular video, natural language, or any open-ended multimodal specification of an imagined world, our Agentic World Model leverages foundation multimodal language models augmented with geometric perception and deterministic verification tools~\cite{zhao2025embodiedr,zhang2025open3dvqa,zhao2026urbanairspace} to synthesize, repair, and continuously expand physically grounded white-box worlds as participants explore. Once live in real-time physics simulation and causal neural streaming, coordinated \emph{in-process editing} mechanisms preserve structural and visual continuity without halting the session---unifying versioned state reconciliation, guarded natural-language command execution, progressive on-the-fly structural articulation, embodied navigation and manipulation, provenance-aware appearance memory, and synchronized stream restyling and re-anchoring.

\paragraph{Real-time causal Render World Model and multi-agent structured memory.}
To translate structural proxies into photorealistic or stylized video at interactive rates, we train a geometry-conditioned Render World Model using canonical depth--normal encoding, gated latent fusion, and multi-branch modality dropout (Section~\ref{sec:render}). We then distill this bidirectional teacher into a few-step causal streaming renderer paired with adaptive rolling and camera-turn-aware KV-cache management, achieving real-time generation exceeding $30\,\mathrm{FPS}$ (Section~\ref{sec:distill-and-kv}). Scaling to multi-agent online sessions, WorldScape~3.0 adopts a \emph{``single authoritative simulation, multi-view parallel rendering''} architecture with non-blocking snapshot handoff, replacing view-entangled raw KV-cache sharing with a \emph{hierarchical coarse-to-fine structured memory} that anchors global scene context, multi-view asset appearance, entity identity, and view-local dynamics across concurrent first-person streams (Section~\ref{sec:multiagent_memory}).

\paragraph{Integrated streaming runtime and qualitative validation.}
Finally, we unify every subsystem inside an end-to-end interactive streaming runtime that coordinates asynchronous real-time physics, live interactive editing, adaptive structural conditioning, viewpoint-aware dynamic re-anchoring, and guided world expansion with smooth portal transitions (Section~\ref{sec:runtime-pipeline}). Validated across open-ended, unbounded-horizon multi-reference rollouts spanning stylized and dense urban environments---alongside interactive single-photograph reconstructions, live editing sessions, and fine-grained embodied hand interactions (Section~\ref{sec:inference-showcase})---WorldScape~3.0 demonstrates strict geometric obedience, rapid-turn stability, and drift-free continuous world synthesis.

Our primary contributions are fourfold:
\begin{itemize}[leftmargin=*,itemsep=2pt,topsep=3pt]
\item \textbf{A multi-source reality-grounded data engine.} We build an end-to-end curation pipeline uniting automated 3D engine capture across dozens of environments (tens of millions of frames), frame-locked real-video-to-3D white-box reconstruction (tens of thousands of clips, forming a hundred-thousand-scale paired corpus), multi-stage quality and geometric filtering, and unified evidence-grounded recaptioning (Section~\ref{sec:data-collection}).
\item \textbf{An executable white-box Agentic World Model with live in-process editing.} We formalize a versioned, extensible Scene IR driven by tool-augmented foundation multimodal language models for open-ended construction, deterministic repair, continuous expansion, and uninterrupted live editing spanning guarded natural-language control, on-the-fly articulation, embodied manipulation, and visual re-anchoring (Section~\ref{sec:agentic-wm}).
\item \textbf{A real-time causal Render World Model and hierarchical multi-agent memory.} We introduce unified canonical geometry conditioning and few-step causal streaming distillation with adaptive KV-cache management exceeding $30\,\mathrm{FPS}$, paired with a centralized authoritative simulation, parallel per-view rendering, and a hierarchical structured memory for cross-view coherence (Sections~\ref{sec:render}--\ref{sec:multiagent_memory}).
\item \textbf{An end-to-end interactive streaming runtime and open-ended validation.} We integrate all subsystems into a responsive live runtime supporting continuous editing, dynamic re-anchoring, and guided expansion (Section~\ref{sec:runtime-pipeline}), validated across open-ended, unbounded-horizon multi-reference rollouts, interactive single-photograph worlds, and fine-grained hand manipulation showcases (Section~\ref{sec:inference-showcase}).
\end{itemize}

\section{Related Work}
\label{sec:related}
%

\paragraph{Executable worlds and neural observations.}
Recent executable world models decouple symbolic-physical state from pixel synthesis by pairing agent-authored code or simulation harnesses with neural renderers. Code World Model~\cite{chen2026cwm} and CoDeR~\cite{fang2026coder} combine code-based scene planning with proxy-conditioned video generation, Matrix-Game~4.0~\cite{zhang2026matrixgame4} couples a game harness with an autoregressive neural renderer at interactive rates, and AgentGarten~\cite{mirros2026agentgarten} links code worlds and simulators to a geometry-conditioned renderer for image-based construction and shared multi-agent play. Building on this paradigm, WorldScape~3.0 pairs a versioned, continuously editable metric white-box Scene IR with unified canonical depth--normal conditioning, causal streaming distillation, and revision-aware synchronization across live structural and appearance edits.

\paragraph{Program construction and stateful interaction.}
ChronoAgentic assigns planning, code generation, visual analysis, and review to agents that construct and repair PyChrono simulations using execution evidence and physics checks~\cite{wang2026chronoagentic}, providing a direct precedent for verification-guided program construction. State World Models uses a Stateful Harness to resolve rule-dependent events, compile rendering instructions, and provide camera guidance from an editable 3D scene to a frozen video model~\cite{chan2026stateworld}, with WorldState-Bench evaluating hidden-state transitions under identical initial views. WorldScape~3.0 extends stateful harnesses from turn-based clip generation to continuous real-time simulation, supporting in-process structural carving, multi-stage embodied IK manipulation, and uninterrupted streaming re-anchoring.


\begin{table}[t]
\centering
\footnotesize
\setlength{\tabcolsep}{3.2pt}
\renewcommand{\arraystretch}{1.20}
\DeclareRobustCommand{\cmark}{\ensuremath{\checkmark}}%
\DeclareRobustCommand{\pmark}{\tikz[baseline=-0.5ex]{\draw[line width=0.5pt] (0,0) circle (0.58ex);\fill (0,0) -- (0,0.58ex) arc (90:270:0.58ex) -- cycle;}}%
\DeclareRobustCommand{\xmark}{\textemdash}%
\caption{\textbf{Comparison across representative interactive and executable world models.} We compare rendering domain (real-world vs.\ simulated), real-time streaming, live in-process editing, unbounded-horizon interaction, live spatial expansion, explicit memory mechanisms, shared multi-agent interaction, and primary application domains (\cmark: native support; \pmark: partial, offline, or implicit support; \xmark: not supported).}
\label{tab:lineage}
\begin{tabularx}{\linewidth}{@{}llcccclc>{\raggedright\arraybackslash}X@{}}
\toprule
\textbf{System} & \textbf{Rendering} & \textbf{\shortstack{Real-\\Time}} & \textbf{\shortstack{Live\\Edit}} & \textbf{\shortstack{Unbounded\\Horizon}} & \textbf{\shortstack{Live\\Expand}} & \textbf{Memory} & \textbf{\shortstack{Multi-\\Agent}} & \textbf{\shortstack[l]{Target\\Domains}} \\
\midrule
Solaris~\cite{savva2026solaris} & Neural (Sim) & \pmark & \pmark & \pmark & \xmark & \pmark\,(Latent) & \cmark & Multiplayer gaming \\
ChronoAgentic~\cite{wang2026chronoagentic} & Simulator only & \xmark & \pmark & \xmark & \xmark & \pmark\,(Logs) & \xmark & Physics sim., robotics \\
Code World Model~\cite{chen2026cwm} & Neural (Proxy) & \xmark & \pmark & \xmark & \xmark & \pmark\,(Code) & \xmark & Content creation, sim. \\
State World Models~\cite{chan2026stateworld} & Neural (Real \& Sim) & \xmark & \pmark & \xmark & \xmark & \pmark\,(Rules) & \xmark & Rule reasoning, eval. \\
Matrix-Game 4.0~\cite{zhang2026matrixgame4} & Neural (Game/Sim) & \cmark & \pmark & \pmark & \xmark & \pmark\,(KV) & \xmark & Playable games, media \\
AgentGarten~\cite{mirros2026agentgarten} & Neural (Real \& Sim) & \cmark & \pmark & \pmark & \xmark & \pmark\,(Replay) & \cmark & Gaming, embodied AI \\
\midrule
\textbf{WorldScape~3.0} & \textbf{Neural (Real \& Sim)} & \cmark & \cmark & \cmark & \cmark & \cmark\,\textbf{(Struct.)} & \cmark & \textbf{Creation, gaming, embodied AI} \\
\bottomrule
\end{tabularx}
\end{table}

\paragraph{Multiple agents and consistent observations.}
ShareVerse combines cross-agent attention with spatiotemporal memory to coordinate generated views and revisits~\cite{zhu2026shareverse}. Solaris develops synchronized multiplayer video/action collection in Minecraft and evaluates movement, memory, grounding, building, and view consistency~\cite{savva2026solaris}. MultiWorld uses agent-specific action conditioning and a global state encoder to support varying agent and view counts~\cite{wu2026multiworld}. Matrix-Game 2.0, Matrix-Game 3.0, and WorldPlay further advance streaming interactive generation and long-horizon geometric consistency~\cite{zhang2025matrix,he2025matrix,wang2026matrix,sun2025worldplay}. WorldScape~3.0 enforces cross-player physical alignment through a single authoritative CPU simulation clock while resolving cross-view appearance drift via a four-tier structured JSON memory rather than view-entangled raw KV cache sharing.

\paragraph{Learned dynamics and interactive video.}
World Models and Dreamer learn latent dynamics for planning and behavior learning~\cite{ha2018world,hafner2023dreamerv3}. Genie learns interactive environments and latent actions from video~\cite{bruce2024genie}. DIAMOND studies diffusion world models for control, showing why visual modeling quality affects behavior~\cite{alonso2024diamond}, while GameNGen directly models a game engine's observations with diffusion~\cite{valevski2024gamengen,ding2025understanding,team2026advancing,fang2026iworldbench,li2026worldarena2}. Rather than relying purely on implicit latent transitions, WorldScape~3.0 exposes an explicit white-box scene state that can be inspected, deterministically validated, physically simulated, and mutated in-process through a structured edit protocol.

\paragraph{Geometry estimation and conditional video generation.}
Monocular and multi-view geometry estimators such as MoGe, MoGe-2, $\pi^3$, and Depth Anything~3 recover metric or affine-consistent 3D structure from RGB imagery~\cite{wang2025moge,wang2025moge2,wang2026pi3,lin2025depthanything3}, while NormalCrafter predicts temporally coherent surface normals using video diffusion priors~\cite{bin2025normalcrafter} and QD-3DT tracks 3D bounding trajectories in monocular video~\cite{hu2023qd3dt}. Large-scale open video backbones including Wan / Wan2.2~\cite{wan2025wan,wan22repo}, HunyuanVideo~\cite{wu2025hunyuanvideo}, CogVideoX~\cite{yang2024cogvideox}, and Cosmos-Transfer1~\cite{alhaija2025cosmos} provide strong generative priors for conditional synthesis~\cite{zhang2023adding,lipman2023flow,yin2024dmd,fang2026worldscapemoe,xu2026uniwam,fang2026caer,tang2026impact}. WorldScape~3.0 unifies noisy predicted internet geometry, calibrated real-video white-box reconstructions, and exact UE buffers under a canonical RGB-cube encoding and single-stream gated latent fusion interface.

\section{Data Collection}
\label{sec:data-collection}

Each training example pairs RGB observations with geometry from the corresponding viewpoints. We obtain this geometry by capturing a running Unreal Engine (UE) scene, reconstructing a real scene along the source camera path, or estimating depth and normals from open-domain video (Table~\ref{tab:data-corpus}). A simulator also records the commands and contacts that produced a motion. In real footage, the evidence for motion comes from the images. We check the geometric pairing and temporal continuity of each source before turning its observations into descriptions for the renderer.

\begin{table}[!htb]
\centering\small
\caption{\textbf{Geometry and supervision across the three data sources.} Alignment refers to the camera viewpoint and the corresponding frame.}
\label{tab:data-corpus}
\renewcommand{\arraystretch}{1.15}
\begin{tabularx}{\linewidth}{@{}>{\raggedright\arraybackslash}p{.20\linewidth}>{\raggedright\arraybackslash}X>{\raggedright\arraybackslash}X@{}}
\toprule
Data source & How geometry is obtained & Paired observations and supervision \\
\midrule
UE trajectories & Render simplified geometry from the camera and poses of the running simulation. & RGB, depth and normals with control inputs, actor states and visible instances. \\
Reconstructed real video & Recover the camera path, model the layout and moving subjects, and render along that path. & Source RGB and renderings of the editable scene, paired by source frame. \\
Open-domain video & Estimate axial depth and surface normals on the same RGB frames. & Real appearance, estimated geometry, valid regions and motion descriptions grounded in the images. \\
\bottomrule
\end{tabularx}
\end{table}

\subsection{Automated Unreal Engine Data Collection Pipeline}
\label{sec:ue-pipeline}

Walking, driving and object manipulation change both the state of the scene and what the camera can see~\cite{gao2024embodiedcity,fang2026worldscapemoe,wang2026handworldbench}. We run each trajectory with the scene's own controller. At each capture step we record the native view and render its simplified geometry while the camera, actor and animated meshes still refer to the same simulation state.

\subsubsection{Trajectory Execution and Synchronized Rendering}

\paragraph{Starting a trajectory.}
A vehicle needs a road position and heading from which it can drive. A walking character needs a surface that supports its collision shape. We draw candidate starts from the scene's road or spawn information, check them against the corresponding movement constraints, and record the accepted start and seed. The controller then applies the trajectory's inputs in the native simulation.

\paragraph{Synchronizing native and proxy views.}
After physics and animation advance, the native scene supplies RGB, the visible instance IDs, and the camera and object transforms. The capture plugin copies the camera projection, object transforms and skeletal poses to an auxiliary scene containing simplified meshes. For a pixel $u$, let $\mathbf X_t(u)$ be the visible point on the simplified surface, $\mathbf c_t$ the camera center and $\mathbf f_t$ its unit forward vector in world coordinates. The camera-axis depth is
\begin{equation}
D_t(u) = \mathbf{f}_t^\top\!\left(\mathbf{X}_t(u) - \mathbf{c}_t\right).
\label{eq:data-axial-depth}
\end{equation}
Timing matters at moving boundaries. If a turning car's proxy pose lags by one frame, a ray through the edge of the native car can already hit the road in the proxy view. We associate the geometry, camera and actor records by frame index, simulation time and snapshot identifier before encoding.

\begin{figure}[!htb]
\centering
\includegraphics[width=\linewidth]{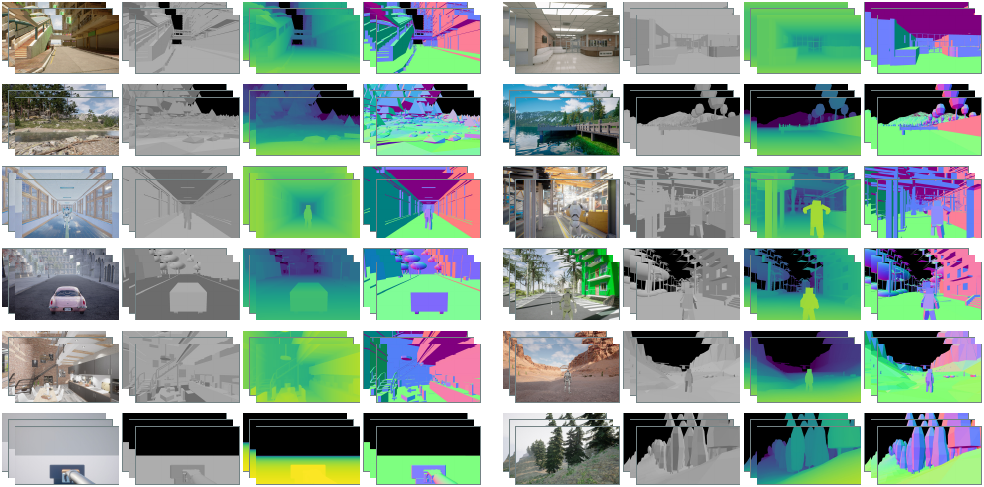}
\caption{\textbf{Synchronized views.} Each scene is shown at the same instants in four channels, from left to right: native RGB, clay shading, camera-axis depth, and surface normals. In the corridor, the walking character is visible in RGB and forms a distinct silhouette in the depth and normal views.}
\label{fig:samples}
\end{figure}

\paragraph{Preserving openings and occlusion boundaries.}
When the native character walks through a doorway, rays through the opening should reach surfaces in the room beyond. Sealing the doorway during mesh reduction would put a wall in front of the camera along a traversable path. We therefore simplify broad surfaces while retaining openings, terrain profiles and the shapes that determine foreground occlusion. Figure~\ref{fig:samples} shows the resulting pairing. The clay view shades the same floating-point normals and depth samples as the two geometry channels (Appendix~\ref{app:ue-proxy-check}).

\subsubsection{Annotating Trajectories from Engine Observations and Scaling Delivery}

\paragraph{Linking commands, motion and visible instances.}
The input stored at frame $t$ in \texttt{states.jsonl} applies to the interval $[t-1,t]$. The actor state and camera pose describe the end of that interval. Successive records thus distinguish how far the actor moved from how far its camera followed or turned. In the native instance image, component IDs identify the pixels visible in RGB. Joining those IDs to \texttt{objects.jsonl} associates visible parts with their parent object as it moves. Appendix~\ref{app:ue-proxy-check} works through one recorded turn using the images and both pose records.

\paragraph{Recording contact and delivering trajectories.}
A collision callback records the simulation time, participants and impact point. When a character pushes forward against a wall, contact involving that character explains why its position changes little despite the command. We retain the trajectory with its input, motion and contact records. The writer archives consecutive frame indices and reads them back in order (Appendix~\ref{app:ue-recovery}).

\begin{figure}[!htb]
\centering
\includegraphics[width=\linewidth]{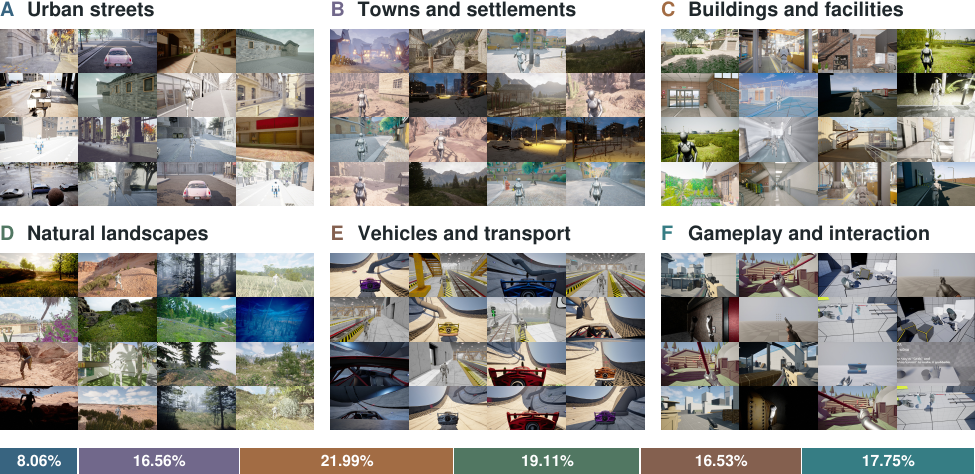}
\caption{\textbf{Scene and activity coverage.} Each panel draws from one category of UE trajectories. The percentages below panels A--F give the share of all recorded UE clips in each category.}
\label{fig:corpus}
\end{figure}

\paragraph{Scene and activity coverage.}
Figure~\ref{fig:corpus} groups trajectories by their dominant setting or activity. Street and town scenes repeatedly bring foreground objects across building facades. Interior openings and uneven terrain constrain where a character can travel, while driving and hand interactions bring moving bodies close to the camera. These recordings provide frames in which the viewpoint, visible geometry and resulting motion can be traced to the running scene.

\subsection{Reconstructing Editable 3D White-Box Scenes from Monocular Video}
\label{sec:whitebox-pipeline}

\begin{figure}[!t]
\centering
\includegraphics[width=\linewidth]{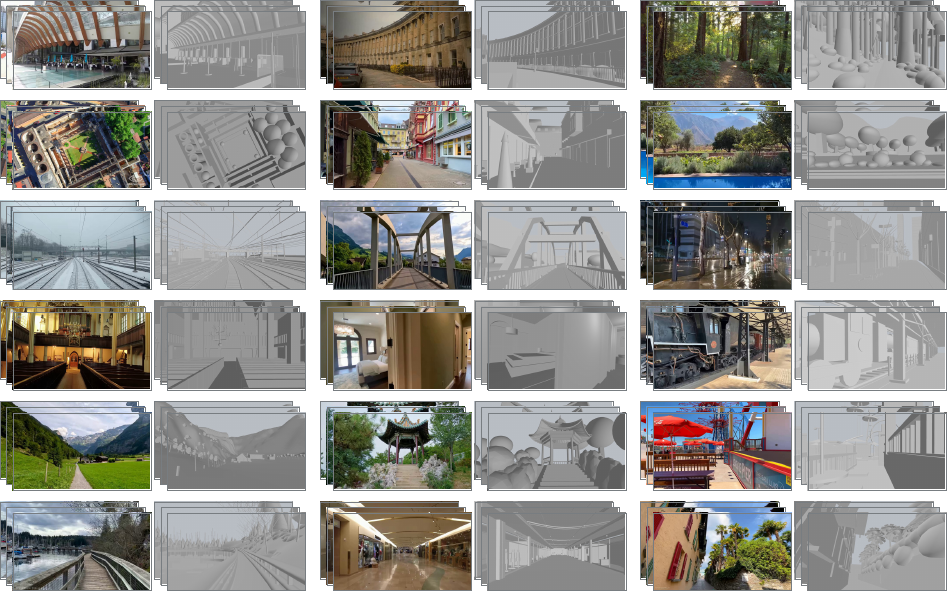}
\caption{\textbf{Multi-frame comparisons of source videos and 3D white-box reconstructions.} The six rows show 18 clips, three per row. Within each pair, the source frames appear on the left and the corresponding white-box renders on the right, matched by frame index and camera viewpoint.}
\label{fig:whitebox-frame-pairs}
\end{figure}

Given a monocular video, we reconstruct an editable 3D scene that can be replayed along the original camera path. The pipeline uses one spatial coordinate system, recovered from the video, and one timeline, indexed by the source frames and their presentation timestamps. The cameras, static geometry and moving subjects share this coordinate system. A source frame index selects both the camera pose and the scene state. This correspondence lets the modeling agent trace an image discrepancy back to a geometric or motion parameter and pairs each output render with its source frame (Figure~\ref{fig:whitebox-frame-pairs}).

\subsubsection{Evidence Construction, Scene Fitting and Paired Export}

\textbf{We initialize the agent's workspace with a multimodal evidence package for each clip.} The package links RGB frames, a thumbnail contact sheet, camera parameters and a coarse point cloud through source frame indices and presentation timestamps. We use Pi3X~\cite{wang2026pi3} to estimate intrinsics, camera poses and geometry on sampled keyframes. Between reliable poses, we interpolate camera centers linearly and rotations spherically at the source timestamps, recording the origin of each pose. The agent selects a view from the contact sheet, retrieves the full frame and its camera, and projects 3D measurements into the image to check contours, support surfaces and occlusion boundaries. Source evidence remains read-only. The workspace stores derived measurements and the editable scene program separately so that revisions can be checked against the same observations.

\textbf{Static modeling fits one layout across the clip.} The agent uses the source images and point cloud to establish local axes and support surfaces, then measures dominant boundaries, heights and relative depths~\cite{zhang2025pointvisiontext,zhang2025open3dvqa}. These measurements parameterize the ground and the structures that occupy most of the image. Where point-cloud coverage is sparse, contours across views constrain the missing surfaces. Repeated assets can share a mesh while retaining independent poses, scales and adjustable parts. A later stage can reuse a registered base scene after verifying its source video, evidence package and scene version.

\textbf{Temporal modeling updates the parts of the scene that change over time.} For independently moving subjects, the agent associates observations across frames in the registered layout. It fits positions, headings and visibility intervals using image contours, visible contact points or registered 3D detections, then projects the trajectories back into the source views. This separates image displacement due to camera motion from subject motion in world coordinates. For an edited clip, the agent also identifies the object or region affected by the edit, its location and its state before, during and after the event. Both motion and event states can be evaluated directly at any source index, including when seeking backward or rendering the same frame twice.

\textbf{Export fixes the reviewed program version and renders it along the source camera path.} For source frame $I_i$, camera intrinsics and pose $(K_i,T_i)$, and scene state $S(i)$, the paired white-box frame is $\widehat I_i=\operatorname{Render}(S(i),K_i,T_i)$. We retain the editable program, the white-box video, a side-by-side comparison and the source-to-output frame map. The exporter checks frame coverage and output order.

\subsubsection{Scene Modeling and Verification with ProxyStudio}
\label{sec:proxystudio}

ProxyStudio loads the scene program and renderer in the agent's workspace and uses the same camera parameters as the exporter. Scene version, source frame and viewing angle can be selected independently. Holding the frame and version fixed while moving the camera reveals the 3D layout. Returning to the same frame and view after an edit isolates the effect of that revision. Replaying a fixed version along the source timeline tests whether alignment persists as the camera and subjects move.

\begin{figure}[!htb]
\centering
\includegraphics[width=\linewidth]{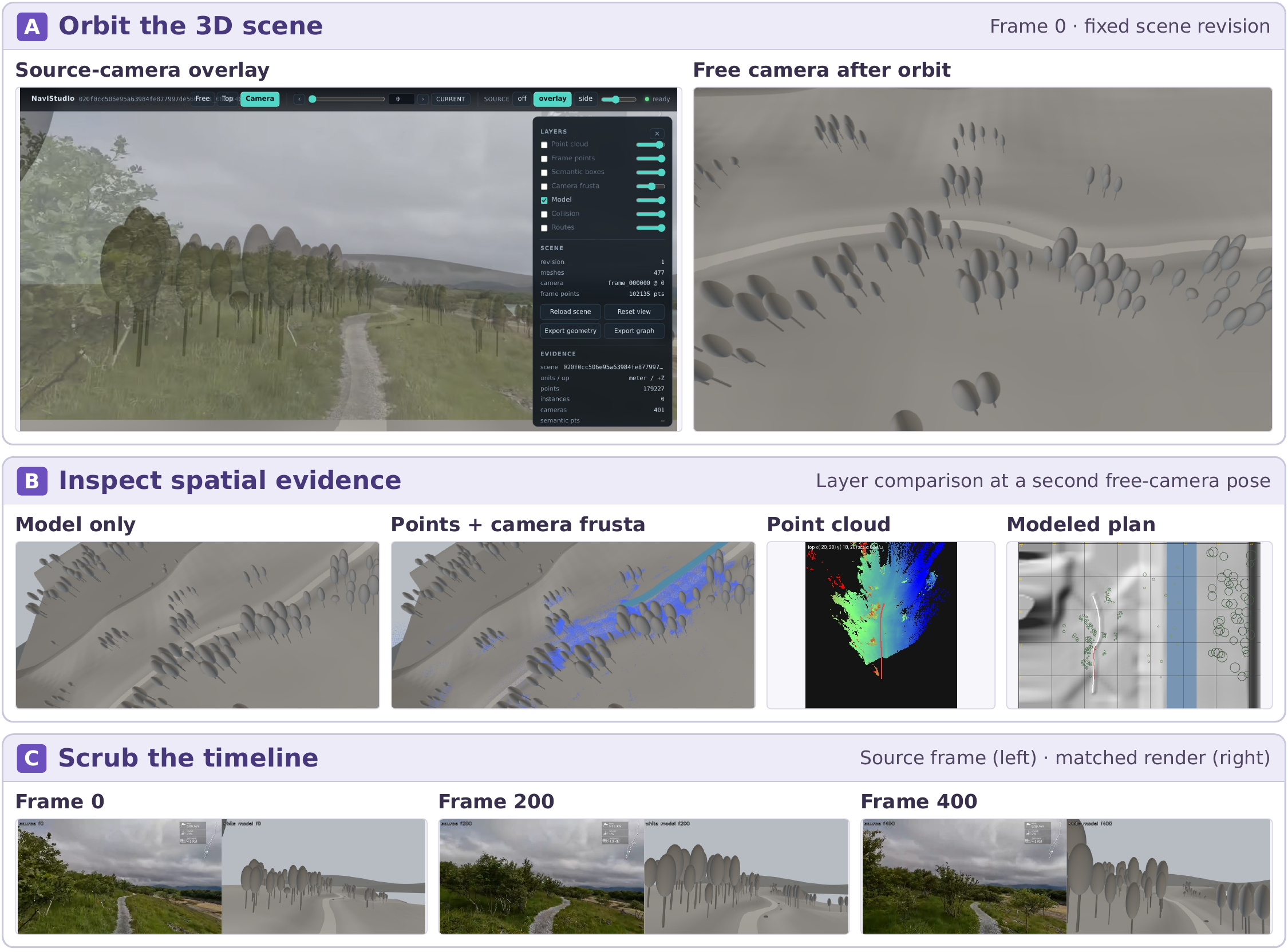}
\caption{\textbf{Interactive inspection of a 3D reconstruction in ProxyStudio.} (A) At frame 0, the source-camera overlay shows how the trail and trees project into the video. Orbiting the same scene reveals their spacing across the hillside. (B) At a second free-camera pose, switching on the point cloud and camera frusta locates the measurements and viewing path relative to the mesh. The top-down point cloud and modeled plan give complementary views of the layout. (C) Scrubbing to frames 0, 200 and 400 compares each source image with the render from its registered camera.}
\label{fig:proxystudio-trace}
\end{figure}

\textbf{The agent turns measurements into a first scene that can be checked from the source viewpoint.} It reads the task and contact sheet, runs measurement scripts in the workspace, and projects spatial points, support surfaces and boundaries into selected frames. A common offset across several views prompts a check of the coordinate axes, camera transforms and scale. Once these agree, the agent encodes the measured layout in the scene program, reloads it and renders from a source camera with the evidence layers hidden (Figure~\ref{fig:proxystudio-trace}).

\textbf{Each revision targets a discrepancy that the agent can inspect again.} A side-by-side view or overlay reveals mismatched contours and occlusion boundaries, which the agent can crop for closer inspection. A second source frame shows whether the discrepancy grows as the camera moves. A top or free view at the original frame reveals the depth ordering and support of objects that overlap in the image. The agent adjusts the relevant geometry, asset transform or motion parameters, verifies that the revised program has loaded, and captures the original frame and view again. A local edit thus requires rendering only the affected views while reusing the cameras, measurements and other scene geometry.

\textbf{A full-sequence preview determines whether the revision is ready for export.} After local checks, the agent inspects selected frames at native resolution for fine contours and contact boundaries. A second pass renders every source frame with a 384-pixel longest side to expose drift, abrupt changes in motion and errors in event timing. If an error appears between keyframes, the agent returns to its source index, revises the program and regenerates the preview. The authoring record and preview manifest identify the final program version for verification at export.

In an asset-reuse comparison on the same three 81-frame clips, the same model built each scene from scratch under both conditions. With reusable assets, mean modeling time fell from 58.8 to 38.5 minutes per clip, and total tool calls across the three clips fell from 801 to 629. These measurements capture the benefit of instantiating and adapting existing assets (Appendix~\ref{app:whitebox-conversion}).

\subsection{Data Cleaning and Multi-Source Filtering}
\label{sec:data-cleaning}

A useful geometry--RGB pair needs a readable image and a continuous account of how the view changes. A cut can join two sharp frames from different scenes. We first screen individual videos and their motion, then check the geometric pairing and group related recordings before dividing them into training windows.

\subsubsection{Video Signal Quality, Temporal Continuity, Defect Screening, and Control Validation}

\paragraph{Video input and image quality.}
We check that the container has a readable video stream and inspect its dimensions and duration. On sampled frames we measure exposure, color and clarity, and score visual quality over the clip. A single blurred frame can erase a silhouette even in an otherwise clear sequence. We therefore test the lowest sampled clarity alongside mean aesthetics and the largest overexposed area.

\paragraph{Temporal continuity.}
We track features between neighboring frames and accumulate translation, rotation and scale changes into an image-motion trajectory $\mathbf p_t$. With local moving average $\bar{\mathbf p}_t$ and valid timestamps $\mathcal T$, the shake score is
\begin{equation}
s_{\mathrm{shake}} =
\left(\frac{1}{|\mathcal{T}|}\sum_{t\in\mathcal{T}}
\lVert \mathbf{p}_t - \bar{\mathbf{p}}_t \rVert_2^2\right)^{1/2}.
\label{eq:data-shake}
\end{equation}
A smooth pan can move far across the image while staying close to its local trend. A rapid reversal increases the residual. For locomotion footage we also use pose jitter when a camera pose record is available. Manipulation footage skips the shake test. Flicker detection measures alternating changes in regional brightness after removal of slow trends. Shot detection identifies transitions that interrupt a continuous view.

\paragraph{Overlays and scene defects.}
Subtitles, watermarks and interface elements can cover the very contour used for geometric conditioning. We check persistent text and watermark scores, then use visual review to identify overlays, a viewpoint passing inside an opaque object, and severe structural distortion.

\paragraph{Manipulation trajectories with control records.}
For robot recordings, we check values against the configured robot's ranges and compare the per-sample dimensions of fields present under the same name in both actions and observations. We scan inward from each end to locate stationary lead-in and trailing intervals. In a reach--grasp--lift sequence, the pause after the gripper closes lies inside the action and is retained.

\subsubsection{Cross-Modal Geometric Consistency, Boundary-Preserving Resampling, and Split Isolation}

\paragraph{Cross-modal geometry alignment and joint validity masking.}
We align color, depth and normals to corresponding frames under a common camera convention. For open-domain video, Depth Anything~3~\cite{lin2025depthanything3} and NormalCrafter~\cite{bin2025normalcrafter} process the same timestamped RGB frames. We use the depth estimator's sky prediction to exclude sky and compare normals against local surfaces back-projected from depth on smooth patches. UE supplies validity and overflow flags for its proxy geometry. A white-box render supplies the surfaces visible from the reconstructed camera. A foreground object that occludes the background can itself have valid depth.

\paragraph{Boundary-preserving spatial resampling and source-specific geometric QA.}
We rescale camera intrinsics with the image dimensions. We resample RGB using area or bilinear filtering and use nearest-neighbor sampling for depth, normals, IDs and masks to preserve the separation of surfaces at silhouettes. For UE, we inspect moving proxy boundaries against the native view (Appendix~\ref{app:ue-recovery}). For reconstructed video, the keyframe overlays and full-clip preview in Section~\ref{sec:whitebox-pipeline} test registration against the source.

\paragraph{Archive integrity, lineage deduplication, and leakage-free split isolation.}
We assign source videos and their detected duplicates to the same split before extracting windows. For UE, we group trajectories by map and the spatial cells traversed by the controlled actor. Overlapping windows inherit their parent trajectory's assignment. Trajectories that cross split boundaries are flagged separately. Appendix~\ref{app:ue-recovery} describes archive verification.

\subsection{Structured Multi-Source Data Annotation and Recaptioning}
\label{sec:data-annotation}

\begin{figure}[!htbp]
\centering
\includegraphics[width=\linewidth]{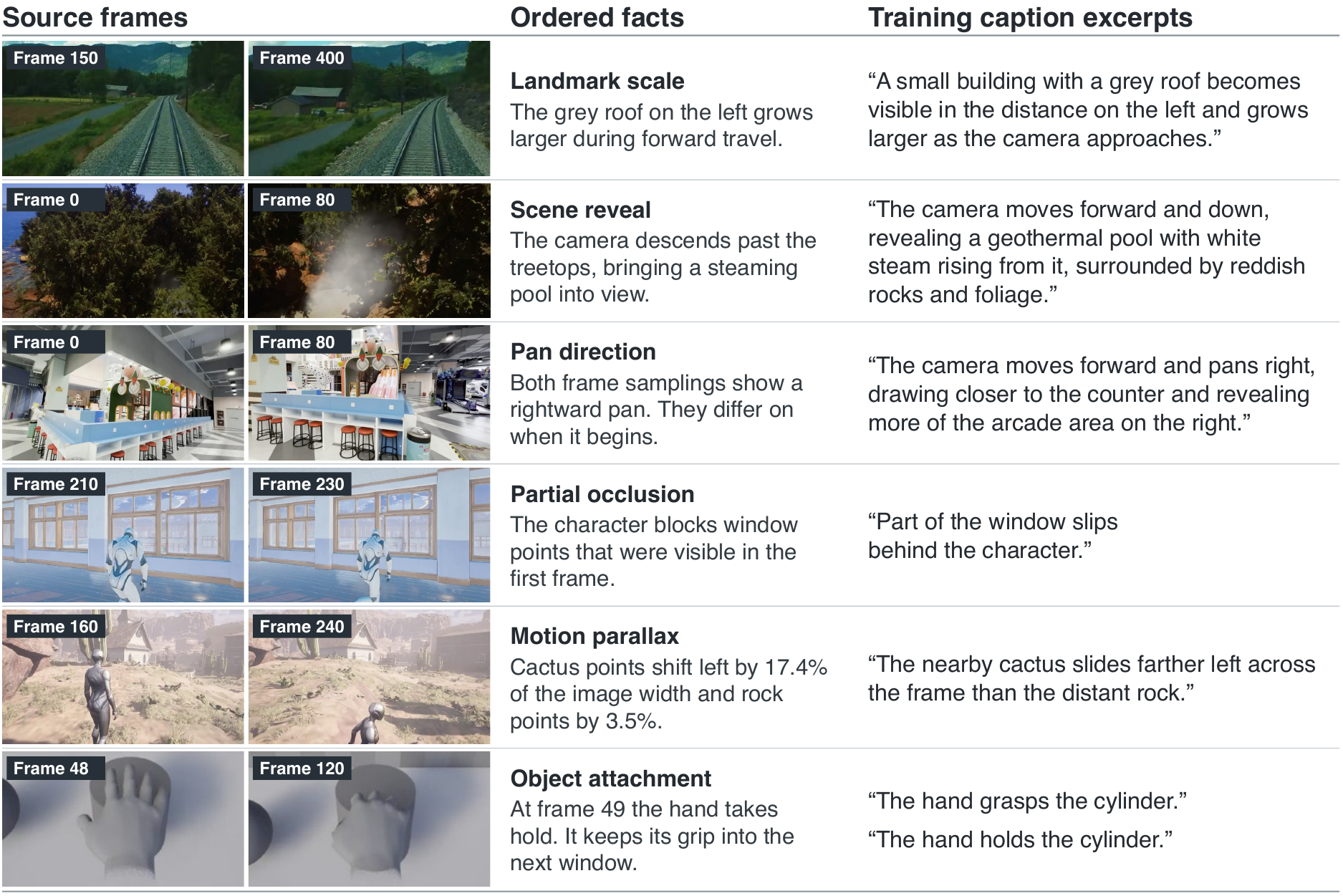}
\caption{\textbf{From source evidence to training captions.} Each row shows two frames, a fact derived from the clip and the corresponding text from the shared caption formatter. Rows 1--3 use vision--language annotations of real railway, geothermal pool and arcade footage. Rows 4--6 use UE records of partial occlusion in a school corridor, parallax in a desert and hand--object attachment. The last row quotes two successive windows as the hand grasps the cylinder and then holds it.}
\label{fig:caption-evidence}
\end{figure}

We turn observations from each source into an ordered record of scene layout, subject motion, camera motion and visible interactions. Each fact refers to the video evidence or engine record that supports it. A shared formatter assembles these facts into a window caption, removing repeated sentences (Figure~\ref{fig:caption-evidence}).

\subsubsection{Real video: visual observation and temporal review}

A vision--language model describes the opening layout, visible changes and final state from sampled frames~\cite{zhao2025urbanvideobench,zhao2025embodiedr}. A second pass checks these observations against the images and assigns motion to the subject or the camera. A sparser temporal pass checks action intervals. In the railway clip in Figure~\ref{fig:caption-evidence}, both samplings show forward camera travel from frame~0 through frame~400. In the arcade, both show a rightward pan but place its onset at different frames. The caption retains the pan direction and leaves its onset unspecified. Appendix~\ref{app:caption-prompts} follows this decision for pedestrians entering and leaving a street view.

\subsubsection{Captures: deterministic rules over engine state}

The engine supplies camera displacement, changes in heading and the native instance image. Displacement along the viewing axes and rotation between poses distinguish forward travel, lateral motion and turns. To select visible subjects, let $\Omega$ be the pixel grid and $I_t(u)$ the native component ID at pixel $u$. The component's visible footprint and fraction of the frame are
\begin{equation}
\mathcal{P}_{t,i} = \{u \in \Omega \mid I_t(u) = i\}, \qquad
v_{t,i} = \frac{|\mathcal{P}_{t,i}|}{|\Omega|}.
\label{eq:data-visible-area}
\end{equation}
We link components to their parent object and track visible surface points across frames. In Figure~\ref{fig:caption-evidence}, points on a corridor window that were visible in the first frame are occluded by the character in the second. In the desert, points on the nearby cactus shift farther left in the image than points on the distant rock. A collision outside the camera view stays in the event log. The caption describes the participating entities visible from that camera.

The hand starts the first window with the cylinder unattached. Attachment begins at frame 49, so the caption says the hand \emph{grasps} the cylinder. The same attachment is active when the next window opens, so the hand \emph{holds} it. The Render World Model receives the episode-initial appearance reference $I_0$, the window's per-frame depth and normals, and its caption $c$ (Section~\ref{sec:render}).

\section{WorldScape 3.0: Next Frontier Agentic World Model}
\label{sec:worldscape}

WorldScape~3.0 separates world structure from visual synthesis across three tightly connected subsystems: an \textbf{Agentic World Model and Interactive Inference Pipeline} that constructs, simulates, edits, and streams a white-box \emph{Scene IR} live (Section~\ref{sec:agentic-wm}); a \textbf{Render World Model} trained via gated latent flow matching (Section~\ref{sec:render}) and distilled for real-time causal streaming (Section~\ref{sec:distill-and-kv}); and a \textbf{Multi-Agent Structured Memory} that scales this loop to concurrent participants without cross-view visual drift (Section~\ref{sec:multiagent_memory}).


\subsection{Agentic World Model and Interactive Inference Pipeline}
\label{sec:agentic-wm}

\begin{figure}[t]
\centering
\includegraphics[width=\linewidth]{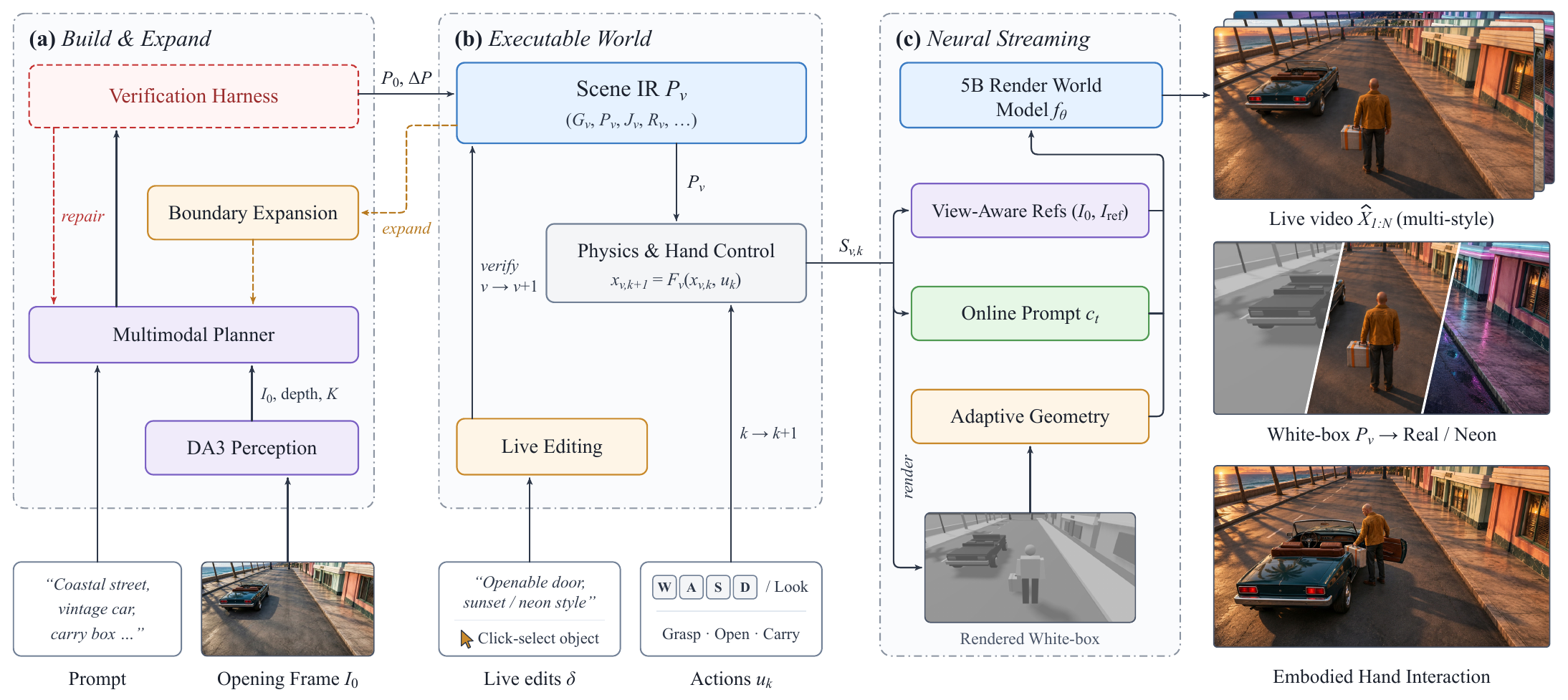}
\caption{\textbf{Overview of the WorldScape~3.0 Agentic World Model and Interactive Inference Pipeline.} \textbf{(a)~Build \& Expand:} From an opening frame ($I_0$) and prompt, Depth Anything~3 and a multimodal planner synthesize a metric white-box scene refined through an iterative verification--repair harness and incremental boundary expansion. \textbf{(b)~Executable World:} A versioned white-box Scene IR ($\scene_v$) separates verified structural live edits ($v \mapsto v+1$) from real-time physics and embodied hand control ($k \mapsto k+1$). \textbf{(c)~Neural Streaming:} The live world state ($\state_{v,k}$) asynchronously drives view-aware references ($I_0, I_{\mathrm{ref}}$), online prompts ($c_t$), and adaptive white-box geometry into the 5B Render World Model ($f_\theta$) for coherent multi-style video and interaction.}
\label{fig:agentic-pipeline}
\end{figure}

Existing executable world models largely treat scene synthesis as an offline compilation step before rollout, making it difficult to repair geometry, expand boundaries, or edit objects mid-session without restarting physics or breaking visual continuity. Our \textbf{Agentic World Model} instead operates over a versioned, structured white-box \emph{Scene Intermediate Representation} (\emph{Scene IR}; Figure~\ref{fig:agentic-pipeline}), aligning directly with our core system pillars: (i)~a versioned, physically executable Scene IR substrate (Section~\ref{sec:scene-ir}); (ii)~open-ended multimodal construction, verification, and continuous boundary expansion (Section~\ref{sec:whitebox-reasoning}); and (iii)~live in-process interactive editing coupled asynchronously to real-time physics and causal video generation (Section~\ref{sec:in-process-editing}), all supported by a reusable Unreal Engine asset library for open-ended scene assembly (Section~\ref{sec:ue-asset-library}).

\subsubsection{Executable, Versioned White-Box Scene IR}
\label{sec:scene-ir}

We represent an interactive scene at discrete structural revision $v \in \mathbb{N}_0$ as an extensible, self-contained metric world program:
\begin{equation}
\scene_v = \bigl(G_v,\, P_v,\, J_v,\, R_v,\, \dots\bigr),
\label{eq:awm-program}
\end{equation}
where $G_v$ specifies matte-clay geometry, editable surface material roles, coarse object proxies, and continuous terrain; $P_v$ defines rigid and compound collision shapes so carved openings and interiors remain physically passable; $J_v$ encodes mechanical joints (e.g., hinges, sliders, and screws) together with grasp bindings; and $R_v$ defines reactive event--action rules triggered by proximity, contact, or user input. Because the representation is modular, additional structured attributes---such as verifiable task goals, cross-world portals, or appearance directives---can be attached seamlessly as new capabilities are introduced.

At each discrete simulation step $k \in \mathbb{N}_0$, an extensible dynamic state $x_{v,k}$ tracks entity poses, velocities, joint configurations, and ongoing interaction or attachment dynamics, forming the authoritative world state $\state_{v,k} = (v, k, \scene_v, x_{v,k})$ updated at high frequency by the physics operator $F_v$:
\begin{equation}
x_{v,k+1} = F_v(x_{v,k}, u_k; \Delta t).
\label{eq:transition}
\end{equation}
Separating continuous physical progression ($k \mapsto k+1$) from discrete structural revisions ($v \mapsto v+1$) allows the world to stay responsive while evolving over time. Whenever a structural edit is proposed, it is verified for geometric and physical consistency before taking effect, so new changes are adopted smoothly without pausing or resetting the ongoing simulation.

\subsubsection{Open-Ended World Construction, Verification, and Expansion}
\label{sec:whitebox-reasoning}

To turn a real observation or open-ended prompt into a physically playable world, construction begins by estimating metric depth and camera calibration from the input image with Depth Anything~3~\cite{lin2025depthanything3}. Conditioned on the opening frame and estimated metric depth, a multimodal LLM plans and builds the scene across spatial regions. Crucially, the planner proposes spatial layout and semantics while persistent entity identities, asset bindings, and visual memory are maintained separately by our structured memory layer (Section~\ref{sec:multiagent_memory}), preventing language hallucinations from corrupting long-term and cross-view consistency. Rather than relying on brittle hand-coded repair rules, the draft scene is refined through a general LLM-driven verification harness: it checks missing or misaligned objects against the original image and depth, infers how objects can be moved, opened, or interacted with along with basic physical relations (such as support, containment, and passable openings), and runs lightweight physics checks that guide iterative correction until the scene is physically valid.

Rather than confining exploration to the initial camera view, the world expands incrementally as participants approach its boundary. Conditioned on the existing layout and visual context, the planner synthesizes coherent neighboring regions and continuous terrain while leaving previously built objects untouched. Each newly generated area is checked for spatial continuity and physical safety before joining the live Scene IR, allowing the environment to grow smoothly alongside ongoing simulation and neural streaming.

\subsubsection{Live In-Process Editing and Interactive Streaming}
\label{sec:in-process-editing}
\label{sec:runtime-pipeline}

Once a scene is running, users and embodied characters can modify structure, appearance, and physical behavior online without restarting the world. Edits can be issued either through natural language or by selecting objects directly on the live video; routine spatial adjustments are resolved immediately while complex multi-step requests are handled by a multimodal planner, with local changes applying reversibly to target objects so the rest of the scene continues simulating uninterrupted~\cite{jian2025airground}. Static structures can also be articulated on demand into openable doors, drawers, or containers that naturally reveal interior spaces and reachable contents when opened. Across both third-person and first-person views, open-ended interactions---such as opening, sliding, grasping, carrying, and moving---are unified under a shared set of basic physical actions, combining navigation with natural single- and two-hand manipulation that keeps hands in realistic contact with objects~\cite{fang2026worldscapemoe,wang2026handworldbench}.

To connect these live dynamics with real-time neural video generation, physical simulation, user interaction, and rendering run asynchronously over the shared Scene IR (Figure~\ref{fig:agentic-pipeline}(c)). When the camera and scene remain still, rendering pauses automatically to prevent visual drift and resumes immediately upon any motion or edit, while prompt, reference, and appearance updates take effect seamlessly without interrupting playback. During exploration, static viewpoints rely on lightweight camera motion, whereas active edits, moving objects, or hand interactions stream live white-box geometry. Online prompts describe only visible entities, realized motion, and active hand interactions, updating semantic details without disturbing spatial structure. Because a single input photograph only anchors appearance near its original viewpoint, the system tracks visibility relative to the initial photo---preserving it near the origin, asynchronously generating and storing geometry-aligned reference views for distant, overhead, or expanded areas, and restoring the original photo upon return. Global style changes and cross-world portals are likewise prepared in the background and activated smoothly once ready.

\subsubsection{Unreal Engine Asset Library}
\label{sec:ue-asset-library}

We brought all assets from our Unreal Engine scenes into a shared library for world construction (Figure~\ref{fig:ue-asset-library}). The collection draws on urban streets, natural landscapes, and scenes built for driving and object manipulation. A scene author can use architectural elements from one environment alongside vehicles or props from another.

\par\smallskip\noindent\begin{minipage}{\linewidth}
  \captionsetup{type=figure,skip=3pt}
  \centering
  \includegraphics[width=0.94\linewidth]{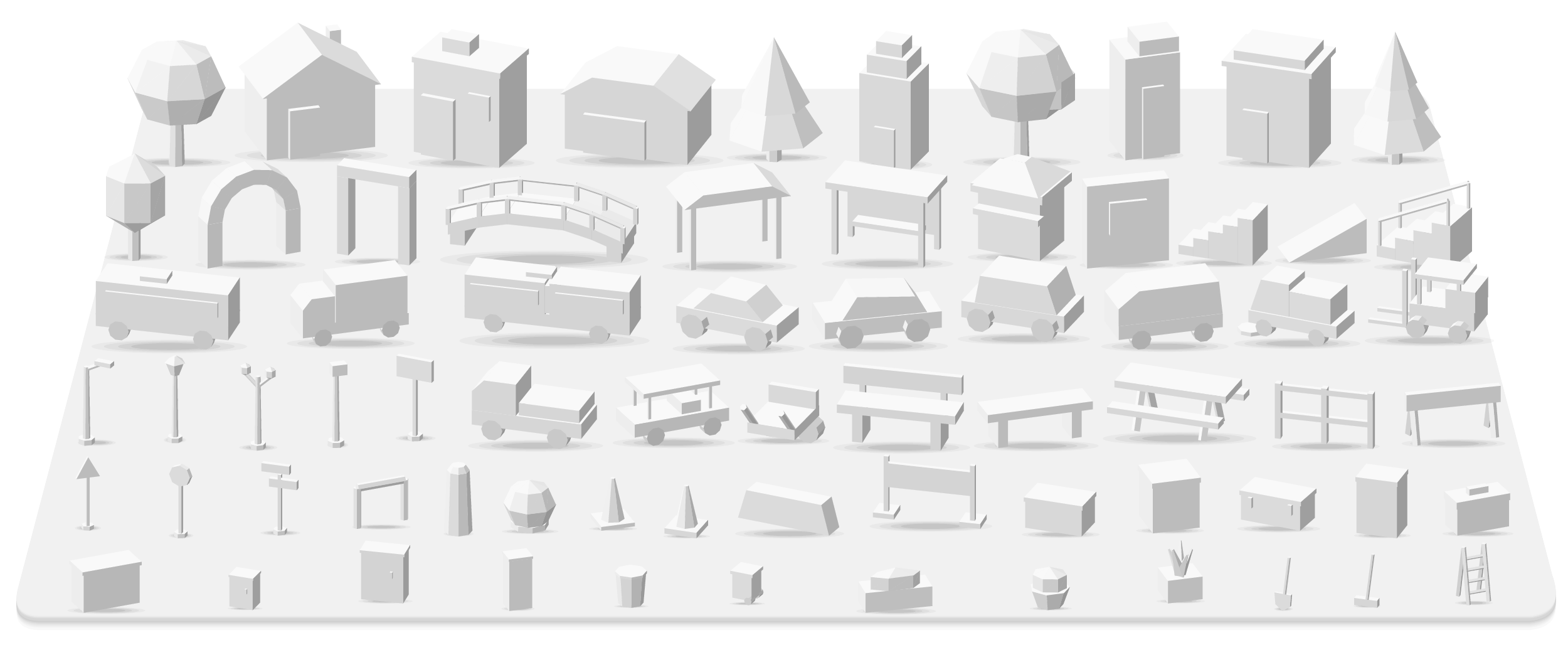}
  \caption{\textbf{Unreal Engine asset library.} Low-poly white-box illustrations of building elements, vegetation, vehicles, street furniture, and small props.}
  \label{fig:ue-asset-library}
\end{minipage}\par\smallskip

These assets serve different spatial roles. Building volumes establish the edges of a street, while trees shape the view along it. At a building entrance, a door frame defines the opening, steps or a ramp connect the sidewalk to a raised floor, and a railing marks the edge of the approach. Vehicles, street furniture, and handheld props can be placed individually within this layout.

Consider a street corner. The orientation and setback of the buildings determine the shape of the corner and the space available for the sidewalk. The author can line the curb with parked cars or use it as a bus stop, with a shelter and bench facing the road and a sign at the boarding point. Both arrangements share the same buildings, sidewalk, and entrances.


\subsection{Training the Render World Model}
\label{sec:render}

\begin{figure}[htbp]
\centering
\includegraphics[width=\linewidth]{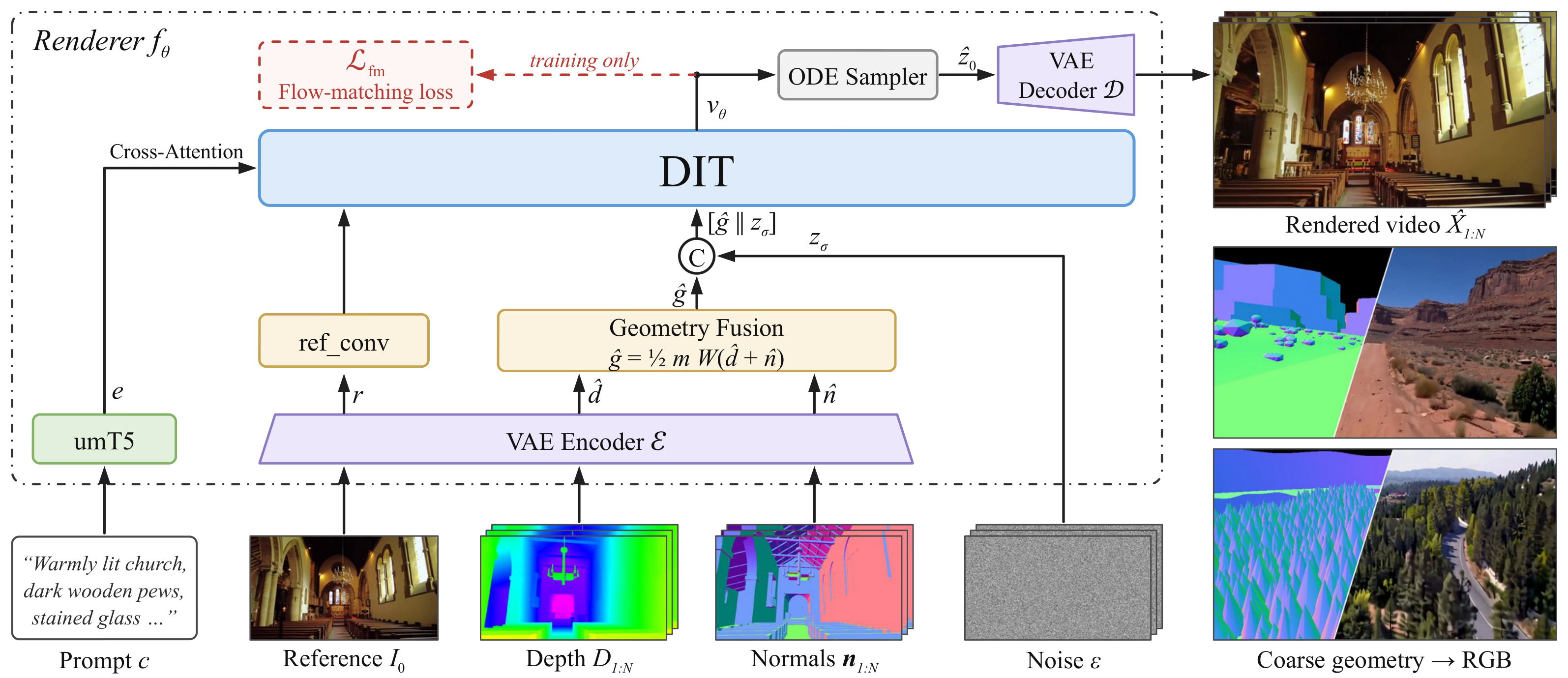}
\caption{\textbf{Training and sampling with the 5B Render World Model.}
The DiT receives fused depth and normal features alongside the noisy video
latent $z_\sigma$, with reference tokens prepended and text supplied through
cross-attention. During training, the flow-matching loss supervises the predicted
velocity $v_\theta$ (red dashed arrow). At inference, the ODE sampler integrates
this velocity field from noise, and the frozen VAE decoder maps the resulting
latent to RGB. The two split views on the right pair coarse geometry with the
corresponding renders.}
\label{fig:render}
\end{figure}

We train a bidirectional renderer to turn a sequence of coarse geometry buffers into an RGB clip. At each frame, camera-axis depth $D_{1:N}$ and surface normals $\boldsymbol{n}_{1:N}$ describe the visible geometry. An episode-initial RGB image $I_0$ anchors the appearance across training windows, and a prompt $c$ describes the window. Figure~\ref{fig:render} shows how the renderer $f_\theta$ uses these inputs to generate $\hat{X}_{1:N}$. Its weights initialize the causal model in Section~\ref{sec:distill-and-kv}.

\subsubsection{Geometry and appearance conditioning}

We use the same camera-space convention for estimated geometry from real videos, rasterized white-clay reconstructions, and Unreal Engine captures (Section~\ref{sec:data-collection}). A frozen Wan video VAE~\cite{wan2025wan,wan22repo} encodes the target clip $X_{1:N}$ into a clean latent $z_0$. The same encoder maps RGB-coded depth, normals, and the reference frame into $\hat d$, $\hat n$, and $r$. A frozen umT5 encoder~\cite{chung2023unimax} embeds the prompt as $e$.

The two geometry streams share a single control input. With the binary geometry gate $m$ and a trainable pointwise projection $W$, the fused latent is
\begin{equation}
\hat{g} = \tfrac{1}{2}\,m\,W(\hat{d} + \hat{n}),
\qquad W \in \mathbb{R}^{C \times C \times 1 \times 1 \times 1}.
\label{eq:fusion}
\end{equation}
With both geometry inputs present and the gate enabled, the identity initialization makes the projection start from their channel-wise average. Applying the gate after the projection suppresses its output when geometry is dropped. We concatenate $\hat g$ with the noisy video latent along the channel dimension. A trainable \texttt{ref\_conv} maps $r$ to a plane of reference tokens prepended to the video tokens. Text enters the backbone through cross-attention.

\subsubsection{Flow-matching objective}

We draw $\varepsilon\sim\mathcal N(0,I)$ and form $z_\sigma=(1-\sigma)z_0+\sigma\varepsilon$. For $u\sim\mathcal U(0,1)$, the shifted schedule $\sigma=5u/(1+4u)$ samples higher noise levels more frequently. The flow-matching target~\cite{lipman2023flow} is the velocity along this path, $\varepsilon-z_0$. We minimize the following loss over the video latents:
\begin{equation}
\mathcal{L}_{\mathrm{fm}}
= \mathbb{E}_{\sigma,\varepsilon}\,
\big\| v_\theta(z_\sigma,\sigma,\hat{g},e,r) - (\varepsilon - z_0)\big\|_2^2 .
\label{eq:fm}
\end{equation}
At inference, the sampler integrates the learned velocity field from noise ($\sigma=1$) toward the clean latent ($\sigma=0$). The frozen decoder maps the video latents to RGB after the reference prefix is removed.

We fine-tune the full 5B renderer backbone. Training samples six conditioning branches, including single-geometry and missing-reference cases~\cite{fang2026caer,tang2026impact}.

\subsection{Real-Time Causal Distillation and KV-Cached Inference}
\label{sec:distill-and-kv}

While the bidirectional Render World Model (Section~\ref{sec:render}) produces geometry-faithful clips, interactive world streaming requires causal generation at low latency. We distill our bidirectional renderer into a few-step causal streaming model paired with adaptive KV-cache management, enabling real-time interactive synthesis.

\subsubsection{Progressive Causal Distillation}

\paragraph{Stage 1: Causal flow adaptation.}
We initialize the causal renderer from the bidirectional model and adapt it to block-causal attention via conditional flow matching. For a target chunk $b$ with clean latent $z_0$, let $c_b$ aggregate the active reference image $I_{\mathrm{ref}}$, camera-space depth $D$ and surface normals $\boldsymbol{n}$, text prompt $c$, and clean preceding latents, with the reference image encoded as a dedicated spatial token plane shared across chunks. Within each training window, we sample $u\sim\mathcal{U}(0,1)$, apply a shifted noise schedule $\sigma=f(u)$, and draw $\epsilon\sim\mathcal{N}(0,I)$ to minimize
\begin{equation}
z_\sigma=(1-\sigma)z_0+\sigma\epsilon,\qquad
\mathcal{L}_{\mathrm{FM}}=\mathbb{E}\!\left[
\operatorname{MSE}_{\mathcal M}\!\left(v_\theta(z_\sigma,\sigma\mid c_b),\epsilon-z_0\right)\right],
\label{eq:flow_matching}
\end{equation}
where $\operatorname{MSE}_{\mathcal M}$ averages over supervised latent elements.

\paragraph{Stage 2: Causal ODE distillation.}
To compress multi-step denoising into a few-step interactive sampler, a frozen Stage~1 teacher generates target trajectories via multi-step Euler integration conditioned on clean history. The student partitions each trajectory into $K$ intervals with endpoints $\sigma_k=f(1-k/K)$ ($k=0,\ldots,K$). Denoting the teacher state at endpoint $k$ by $z^{\mathrm{T}}_{\sigma_k}$, the student predicts the interval-averaged velocity:
\begin{equation}
\bar v^{\mathrm{T}}_k=\frac{z^{\mathrm{T}}_{\sigma_{k+1}}-z^{\mathrm{T}}_{\sigma_k}}{\sigma_{k+1}-\sigma_k},\qquad
\mathcal{L}_{\mathrm{ODE}}=\mathbb{E}\!\left[\sigma_k^2\,
\operatorname{MSE}_{\mathcal M}\!\left(v_\phi(z^{\mathrm{T}}_{\sigma_k},\sigma_k\mid c_b),\bar v^{\mathrm{T}}_k\right)\right],
\label{eq:ode_regression}
\end{equation}
under the masked supervision objective $\mathcal{M}$ in Eq.~(\ref{eq:flow_matching}). Learning interval-averaged velocities along the teacher trajectory allows the distilled student to support flexible step budgets at inference time.

\paragraph{Stage 3: Distribution-matching refinement.}
To align autoregressive student rollouts with the teacher distribution under self-conditioned exposure, we apply distribution-matching refinement~\cite{yin2024dmd} over generated histories, preserving sharp geometric and textural details across extended horizons.

\subsubsection{Adaptive KV-Cache Management}

Unbounded causal rollouts face two coupled bottlenecks: growing attention cost over long histories and visual drift when the camera undergoes large viewpoint shifts. We address both through complementary cache-management mechanisms:

\paragraph{Within-chunk KV reuse and bounded history.}
During few-step denoising of a chunk, the clean history prefix remains invariant across denoising steps. Rather than recomputing prefix attention at every step, we compute the prefix keys and values once on the first denoising step and reuse them across subsequent steps within the chunk, while bounding retained history to a compact sliding window~\cite{zhao2026densitykv}.

\paragraph{Pose-anchored cache refresh.}
In long-horizon navigation, large camera viewpoint changes render earlier cached visual tokens geometrically misaligned with the current view. Our runtime tracks camera pose displacement relative to an active spatial anchor; once viewpoint divergence or temporal span exceeds a geometric visibility criterion, the temporal KV history is re-anchored to the current pose while retaining the active reference token plane, preventing ghosting without sacrificing global scene consistency.

\subsubsection{Interactive Inference and Speed--Fidelity Trade-Off}

Combining few-step causal ODE distillation with within-chunk KV reuse and pose-anchored cache refresh substantially reduces per-chunk denoising steps and eliminates redundant prefix attention computation, making real-time interactive streaming practical without sacrificing geometric consistency.

Moreover, because the distilled student is trained across multiple trajectory intervals, it natively supports elastic inference step budgets at test time without retraining. Practitioners can adjust the sampling step count according to latency constraints, trading off fine-grained visual fidelity against generation speed across different interactive scenarios.

\subsection{Multi-Agent Extension and Memory Maintenance}
\label{sec:multiagent_memory}

Scaling interactive world models from single-user exploration to real-time multi-agent online interaction introduces two tightly coupled challenges: (1)~\textbf{global physical and causal consistency}, ensuring that movement, collisions, and interactions among multiple players obey a single unified world state; and (2)~\textbf{cross-view and long-horizon visual consistency}, ensuring that the same scene landmarks and active entities retain stable semantic identity and visual appearance when observed from different viewpoints or revisited across time. To address both challenges simultaneously, we adopt a unified architectural principle: \textbf{an authoritative engine governs world truth, neural world models perform parallel per-view rendering, and an explicit structured memory bridges long-term appearance consistency across viewpoints}.

\subsubsection{Multi-Agent Extension and Real-Time Online Interaction}
\label{subsec:multiagent_interaction}

\begin{figure}[t]
    \centering
    \includegraphics[width=\linewidth]{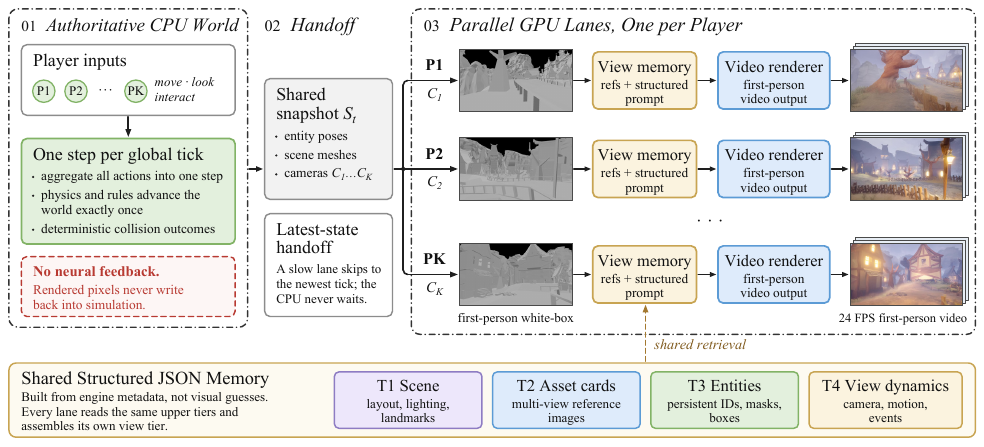}
    \caption{\textbf{End-to-end pipeline from Coding white-box proxies to real-time multi-agent online interaction.} A single authoritative world on the CPU maintains a unified physical space and global simulation clock, aggregating all players' actions to advance the world once per tick. Shared world snapshots are distributed across parallel rendering streams, where each player extracts an independent first-person Coding white-box view and drives a dedicated streaming world model in real time.}
    \label{fig:multiagent_pipeline}
\end{figure}

\paragraph{Decoupled Interface via Coding White-Box Proxies.}
Building upon our single-agent interactive world model, we use a \textbf{Coding white-box proxy} (programmatic scene geometry) as the structured intermediate interface between underlying world logic and neural video synthesis. Rather than carrying photorealistic textures or complex lighting, the white-box representation faithfully encodes scene geometry, spatial layout, entity kinematics, and camera poses, delegating surface appearance and photorealistic illumination entirely to the streaming world model. This clean separation between structural dynamics and neural appearance generalizes naturally to multi-agent settings: once the underlying environment maintains a coherent geometric state for multiple agents, the single-player simulation-and-rendering pipeline extends directly into a \textbf{``single authoritative simulation, multi-view parallel neural rendering''} paradigm (Figure~\ref{fig:multiagent_pipeline}).

\paragraph{CPU Side: Unified Physical Space and Global Clock.}
To guarantee that all participants inhabit a single causally consistent environment, a unified authoritative world runs on the CPU under a single global simulation clock. At each simulation tick, the session layer aggregates control inputs from all active players---including locomotion, camera orientation, and discrete interaction commands---into a synchronized multi-agent action step. The physics and rule engine then advances the world state \textbf{exactly once} within one shared coordinate system and unified timeline. All spatial positions, collision resolutions, object state transitions, and interaction outcomes are adjudicated deterministically by the authoritative engine; neural rendering outputs never feed back into physical simulation. After each step, the engine publishes a single shared world snapshot containing updated entity states, shared geometric scene instances, and each player's first-person camera pose.

\paragraph{GPU Side: First-Person View Extraction and Parallel Real-Time Rendering.}
In contrast to the centralized single-step simulation on the CPU, visual generation scales horizontally across parallel rendering streams, with each stream dedicated to an individual player. Each rendering stream asynchronously consumes the shared world snapshot, indexes its assigned player's first-person camera parameters, and rasterizes view-specific depth and surface normal buffers of the first-person Coding white-box proxy from the shared scene geometry. Although all players observe the exact same underlying physical geometry and entity trajectories, perspective projection, occlusion relationships, and screen-space layouts are determined independently by each first-person camera. Each first-person white-box stream then serves as the spatial and motion conditioning signal for an independent streaming world-model instance running in parallel, synthesizing a low-latency photorealistic stream for the corresponding player.

\paragraph{State Isolation and Non-Blocking Synchronization.}
To preserve both parallel throughput and real-time responsiveness, the system enforces a strict boundary between shared state and view-local state. Physical space, the global clock, and authoritative interaction facts are strictly shared across all players, whereas first-person white-box rasterization, short-term visual KV caches, and temporal decoder states remain isolated per player stream. Moreover, snapshot distribution follows a non-blocking latest-state handoff policy: if an individual rendering stream experiences temporary latency, it automatically advances to the newest world snapshot without stalling the authoritative CPU simulation or degrading the frame rate of other players. This design achieves consistent cross-player physical alignment while scaling rendering capacity smoothly with the number of concurrent agents.

\subsubsection{Fine-Grained Structured JSON Memory}
\label{subsec:json_memory}

\begin{figure}[t]
    \centering
    \includegraphics[width=\linewidth]{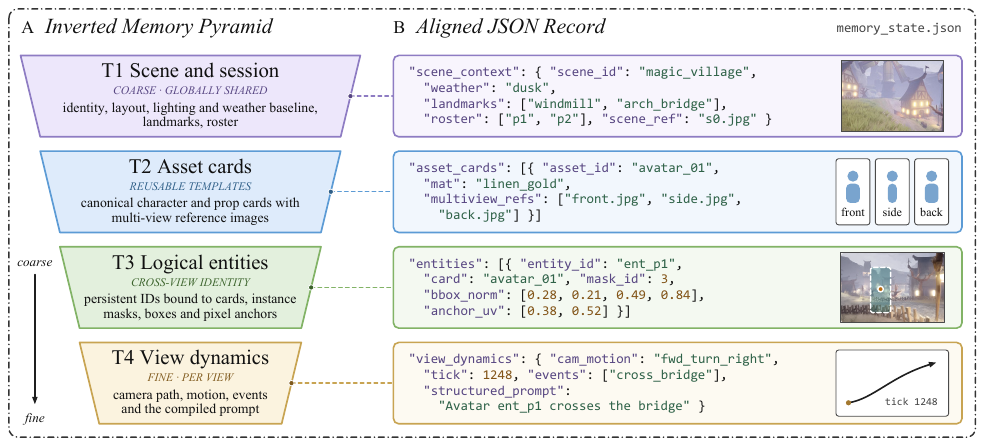}
    \caption{\textbf{Coarse-to-fine inverted pyramid memory hierarchy aligned with its structured JSON representation.} Left: four-tier semantic refinement from macro scene context and reusable multi-view asset references down to spatially grounded logical entities and instantaneous view-conditioned dynamics. Right: horizontally aligned JSON schema integrating structured fields, multi-view reference images, instance masks, and spatial point/box anchors.}
    \label{fig:memory_pyramid_json}
\end{figure}

\paragraph{From Implicit Cache Sharing to Explicit Structured JSON Memory.}
Under parallel multi-view rendering, sharing Coding white-box geometry guarantees that players observe mutually consistent positions, poses, and interactions, yet geometry alone cannot prevent appearance drift of characters or static landmarks across viewpoints and revisit intervals. Directly sharing raw visual KV caches across agents is also ineffective, as latent visual keys and values are tightly entangled with source camera poses, depth ordering, and view-dependent occlusions, leading to ghosting and identity distortion under novel viewpoints. To overcome these limitations, we introduce an explicit, \textbf{fine-grained structured JSON memory} system. With structural scene context and entity states populated deterministically from authoritative engine metadata, this memory unifies hierarchical semantic descriptions, \textbf{multi-view reference images}, spatial grounding cues, and \textbf{structured prompts} into a shared persistent representation accessible to all rendering streams. Directly generalizing the single-agent provenance \texttt{caption\_memory} (\texttt{user} $>$ \texttt{first\_frame} $>$ \texttt{observed} $>$ \texttt{planned}) and asynchronous SAM~2.1~\cite{ravi2024sam2} plus Set-of-Mark~\cite{yang2023som} observation loop, this multi-agent architecture elevates per-entity appearance provenance into a shared cross-view store while avoiding the view entanglement of implicit cross-agent attention or shared latent histories in recent multi-agent world models~\cite{zhu2026shareverse,savva2026solaris,wu2026multiworld,tang2026mawam}. User-locked edits, initial-frame anchors, mask-verified directional observations, and planned expansion priors thus propagate coherently across all concurrent participants without cross-camera KV interference.

\paragraph{Coarse-to-Fine Inverted Pyramid Hierarchy.}
To support both cross-session asset reuse and precise per-view retrieval during real-time inference, the structured JSON memory is organized as a \textbf{four-tier coarse-to-fine inverted pyramid} (Figure~\ref{fig:memory_pyramid_json}):

\begin{itemize}[leftmargin=1.5em, itemsep=3pt, topsep=3pt]
    \item \textbf{Macro Scene and Session Tier (Coarse, Globally Shared):} Positioned at the top of the pyramid, this tier defines the global semantic scaffold of the world---including scene identity, spatial layout, lighting and atmospheric baseline, persistent static landmarks, and the active session roster---anchored by scene-level reference imagery to establish a unified stylistic prior across all viewpoints.
    \item \textbf{Asset and Multi-View Appearance Tier (Asset, Reusable Templates):} Narrowing to reusable visual assets, this tier maintains canonical appearance cards for characters and key objects, recording structural categories, apparel or part configurations, authored material attributes, and \textbf{multi-view reference images}. By capturing fine-grained textures and geometry from multiple canonical angles, multi-view references lock visual identity consistently whenever an asset template is instantiated or observed from novel perspectives.
    \item \textbf{Logical Entity and Spatial Grounding Tier (Entity, Cross-View Identity Alignment):} This tier binds specific in-session logical entities---players, NPCs, and interactive props---via globally persistent entity identifiers linked to their canonical appearance cards and multi-part rendering instance IDs. Within any specific camera frame, instance masks filter salient visible entities and compute tight normalized bounding boxes together with interior pixel anchor points, grounding abstract identity records directly onto concrete screen-space regions.
    \item \textbf{Instantaneous Dynamics and View-Conditioned Tier (Fine, View-Specific Assembly):} Sitting at the apex of the inverted pyramid, this finest tier records short-horizon camera trajectories, observed subject motion and action intervals, and engine-confirmed interaction events. It serves as the runtime assembly layer that fuses shared upper-tier appearance memory with the current camera's instantaneous geometric dynamics~\cite{su2026worldscapepolicy2}.
\end{itemize}

\paragraph{Cross-View Retrieval and Structured Prompt Assembly.}
During online multi-agent generation, each player's rendering stream executes a \textbf{shared-retrieval, view-specific-assembly} workflow against the same JSON memory hierarchy. Whenever multiple players observe the same entity or environment region from distinct viewpoints, their pipelines query identical upper- and mid-tier entries via unified entity identifiers, retrieving exact-match scene context, material specifications, and multi-view reference images to enforce cross-view visual coherence. Simultaneously, each stream combines the current authoritative world snapshot with its own first-person camera to compute view-dependent visibility, bounding-box and point anchors, relative camera dynamics, and active interaction events, compiling them into a clean \textbf{structured text prompt} paired with a view-selected reference image. Fed alongside the rasterized depth and normal buffers of the first-person Coding white-box stream into each player's streaming world model, this structured JSON memory reduces the semantic drift of free-form text conditioning and anchors long-term cross-view consistency while allowing every player to maintain an independent, low-latency short-term visual cache.


\section{Qualitative Showcase of WorldScape 3.0}
\label{sec:inference-showcase}

To show how \textbf{WorldScape~3.0} works in practice, this section moves from individual components to a complete end-to-end session. Section~\ref{sec:showcase-whitebox} focuses on the playable \emph{white-box scene}, covering multimodal building, unbounded expansion, cross-world portals, and live editing. Section~\ref{sec:showcase-render} focuses on visual generation with our \emph{Render World Model}, showing multi-style rendering over the same 3D layout as well as fine-grained hand-object interactions. Finally, Section~\ref{sec:showcase-e2e} brings both halves together in one continuous interactive session starting from a single real-world photograph, combining live editing, two-hand interaction, scene expansion, multi-style streaming, and consistent revisits to earlier viewpoints.


\subsection{White-Box World State Construction and Evolution}
\label{sec:showcase-whitebox}

Because WorldScape~3.0 separates 3D world structure from visual appearance, every interactive session begins and evolves inside an inspectable, physically playable white-box Scene IR ($\scene$). Below, we show pure matte-clay white-box results across three core stages: building worlds from diverse inputs (Section~\ref{sec:showcase-construction}), expanding beyond initial boundaries and connecting worlds through portals (Section~\ref{sec:showcase-unbounded}), and editing objects or interacting with them live (Section~\ref{sec:showcase-editing}).

\subsubsection{Open-Ended Agentic World Construction}
\label{sec:showcase-construction}

WorldScape~3.0 turns diverse inputs (natural language, a single photograph, a monocular video, depth, surface normals, or spoken audio descriptions) into a unified, physically playable white-box scene ($\scene_0$). Using multimodal language models together with geometric perception and physical checks, the system estimates metric layout, builds matte-clay geometry and terrain, and prepares collisions and interactive parts for immediate simulation.

\begin{figure}[tbp]
\centering
\includegraphics[width=\linewidth]{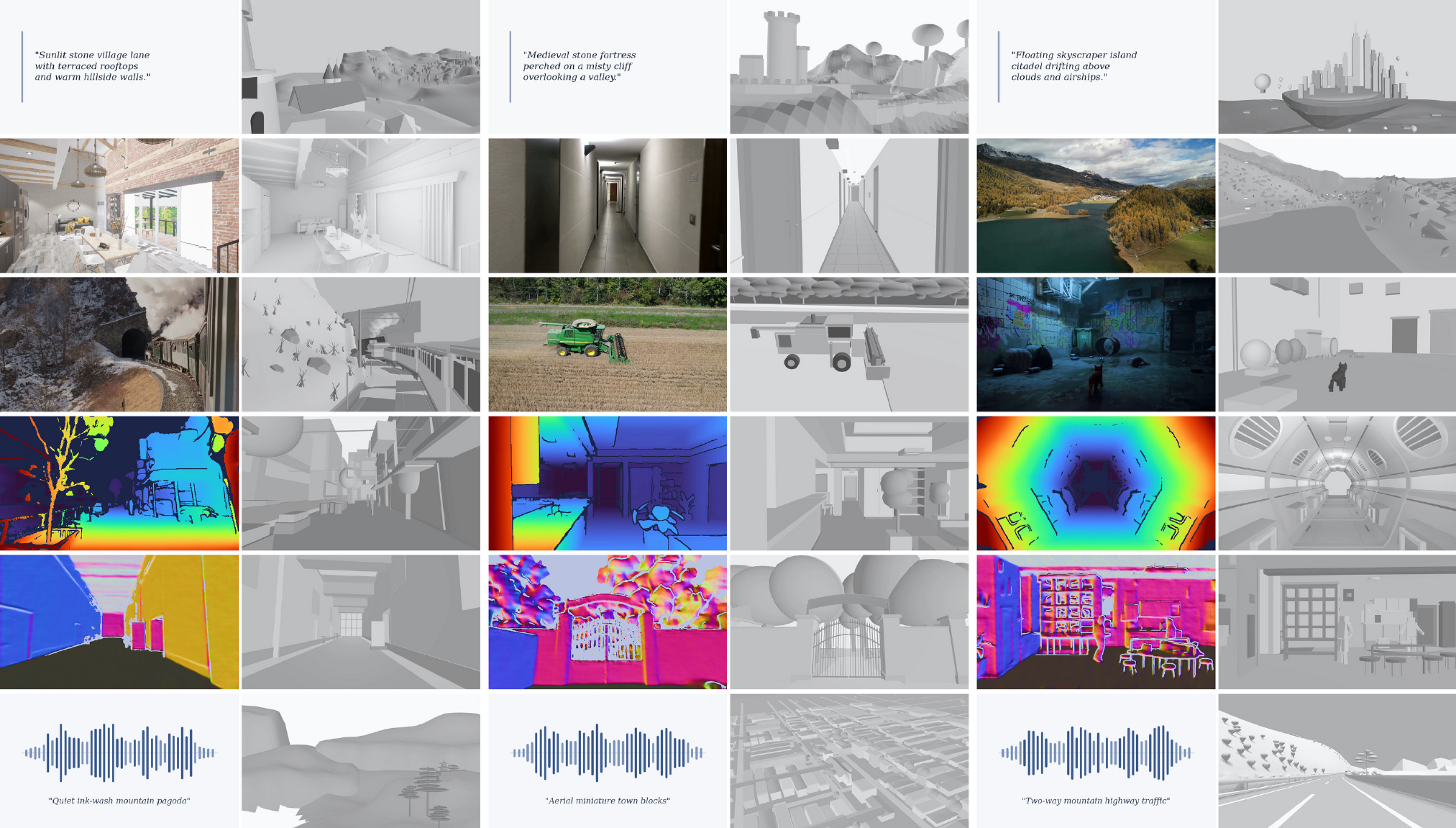}
\caption{\textbf{Open-ended multimodal white-box world construction.} Each row shows three input-to-white-box pairs built from a different modality (top to bottom: text, single photograph, monocular video, depth, surface normals, and audio).}
\label{fig:showcase-multimodal-whitebox}
\end{figure}

As shown in Figure~\ref{fig:showcase-multimodal-whitebox}, every modality produces consistent matte-clay geometry without manual 3D modeling. Text and spoken descriptions generate coherent architectural and terrain layouts; single photographs and videos preserve camera perspective and object motion; and depth or normal maps lift directly into scale-consistent indoor and outdoor scenes.

\subsubsection{Unbounded Spatial Expansion and Cross-World Portals}
\label{sec:showcase-unbounded}

Interactive worlds should not stop at the edge of the initial view or degrade during long exploration. In WorldScape~3.0, the white-box scene grows smoothly as participants approach its boundary, while cross-world portals link distinct environments and preview the destination directly through the opening before stepping across.

\begin{figure}[tbp]
\centering
\includegraphics[width=\linewidth]{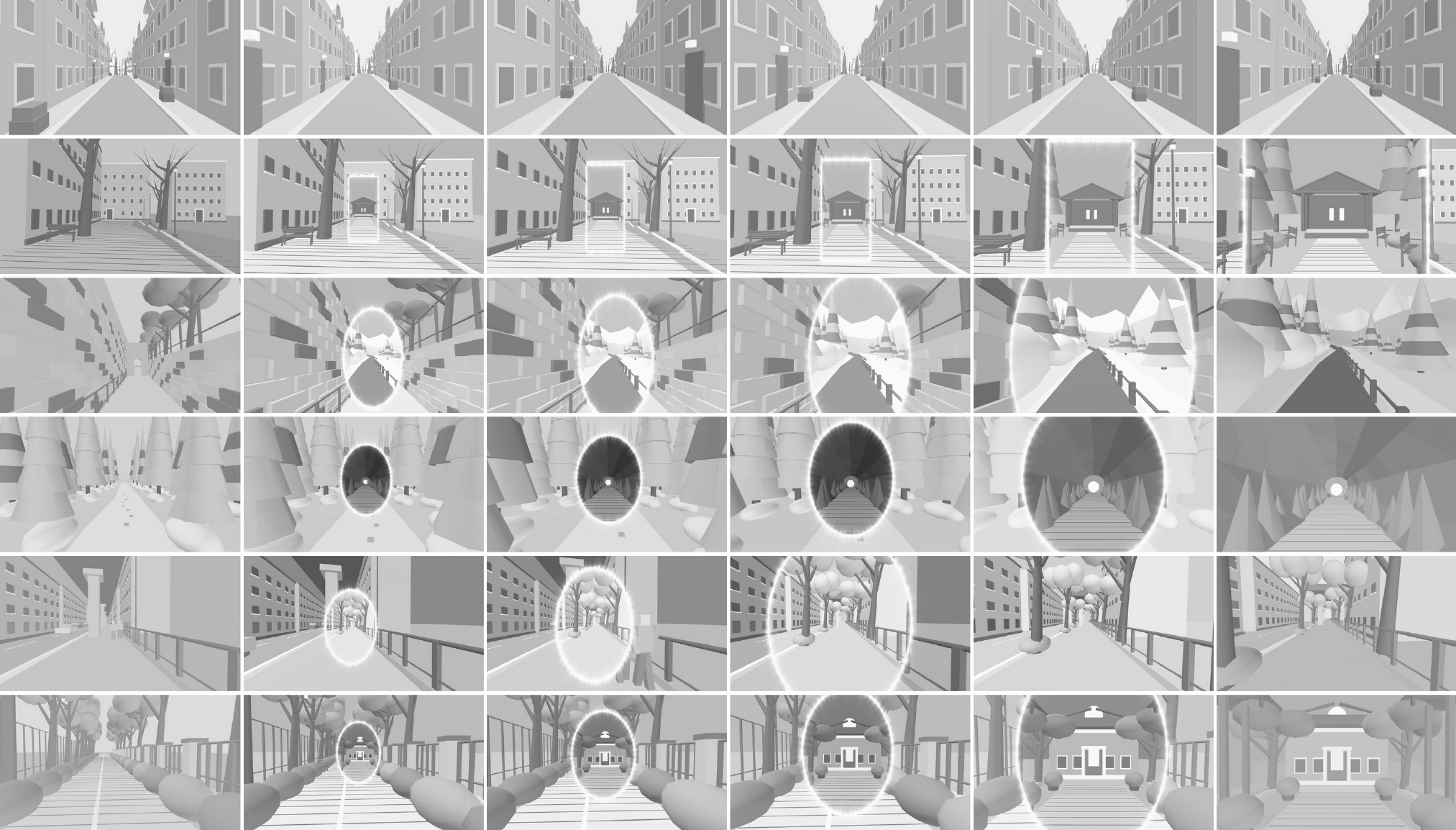}
\caption{\textbf{Unbounded spatial expansion and cross-world portals.} Each row shows six sequential white-box frames: continuous street corridor expansion (top row) and five cross-world portal transitions between distinct scenes (rows two to six).}
\label{fig:showcase-unbounded-whitebox}
\end{figure}

Figure~\ref{fig:showcase-unbounded-whitebox} shows both continuous expansion and portal traversal in pure matte-clay view. Walking forward extends matching buildings, sidewalks, and planters seamlessly, while rectangular and circular portals reveal the aligned geometry of the next world before smoothly transitioning into it.

\subsubsection{Live In-Process Interactive Editing}
\label{sec:showcase-editing}

Because objects, collisions, and movable parts are represented explicitly in the versioned Scene IR, users and characters can reshape objects, trigger local events, and manipulate doors or drawers live without pausing physics.

\begin{figure}[tbp]
\centering
\includegraphics[width=\linewidth]{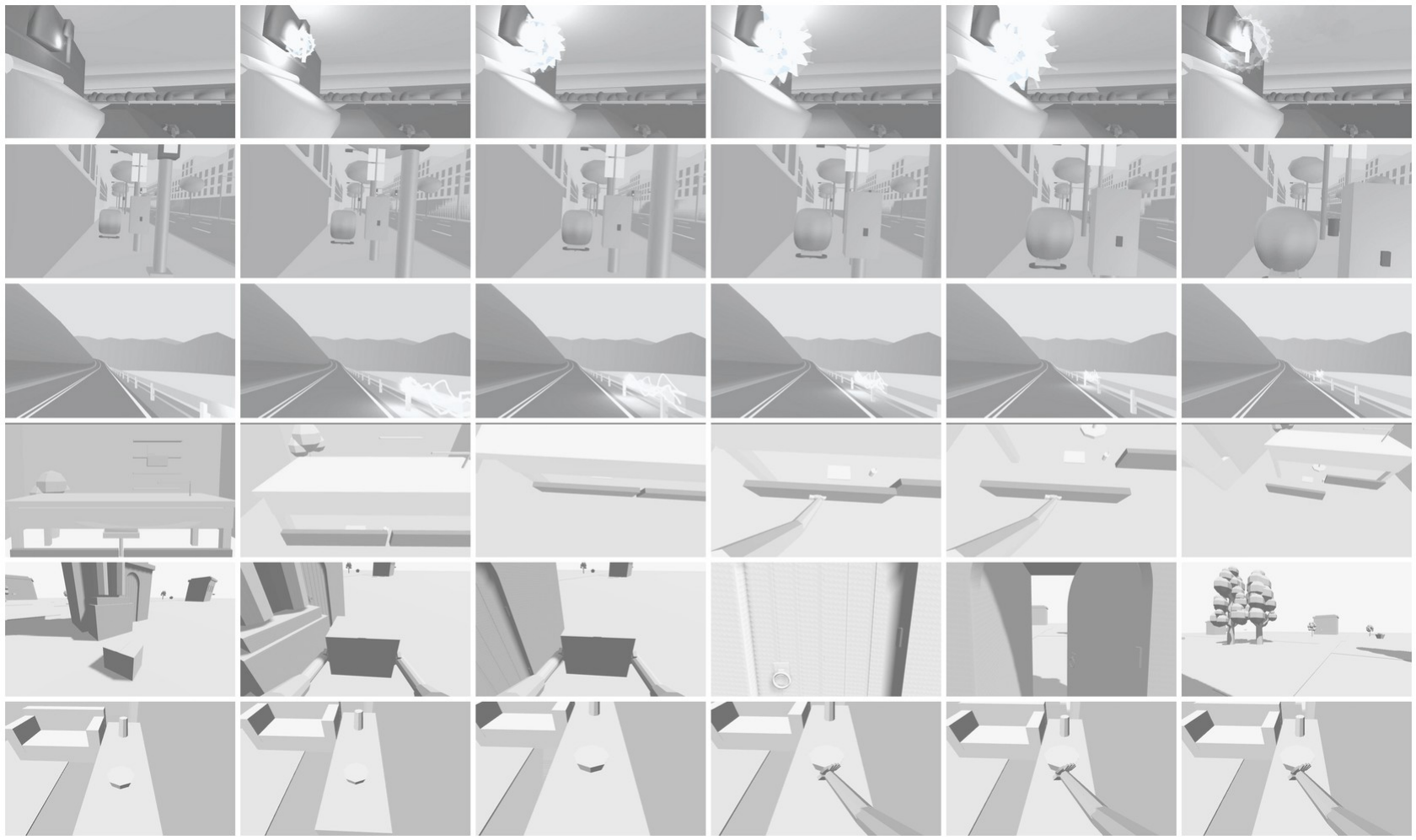}
\caption{\textbf{Live interactive editing and first-person manipulation.} Each row shows six sequential white-box frames. The top three rows show localized live edits and dynamic events (a bridge pulse, a growing cart, and an electric arc along a highway guardrail); the bottom three rows show first-person manipulation (opening a desk drawer, carrying a parcel and opening a hinged door, and lifting a tabletop bowl).}
\label{fig:showcase-editable-assets}
\end{figure}

In Figure~\ref{fig:showcase-editable-assets}, local events and size edits affect only the targeted objects while leaving the surrounding scene untouched, and first-person hand control cleanly opens sliding drawers, swings hinged doors, and lifts objects without clipping. Every edit is verified before taking effect so the simulation continues uninterrupted.


\subsection{Visual Synthesis with the Render World Model}
\label{sec:showcase-render}

Guided by the depth, surface normals, motion prompts, and scene memory from the white-box world, our Render World Model generates coherent video streams in real time. Below, we show its visual quality along two axes: multi-style rendering and fine-grained interactive rendering.

\subsubsection{Diverse Stylized Video Rendering}
\label{sec:showcase-stylized}

Because visual appearance is separated from white-box geometry, the same 3D scene and camera path can be rendered in very different styles, lighting, and weather simply by changing the appearance reference or style prompt. This lets users restyle an entire interactive world on the fly, from realistic daylight and rainy nights to painterly, storybook, or sci-fi looks, without changing the underlying 3D layout or physics.

\begin{figure}[htbp]
\centering
\includegraphics[width=\linewidth]{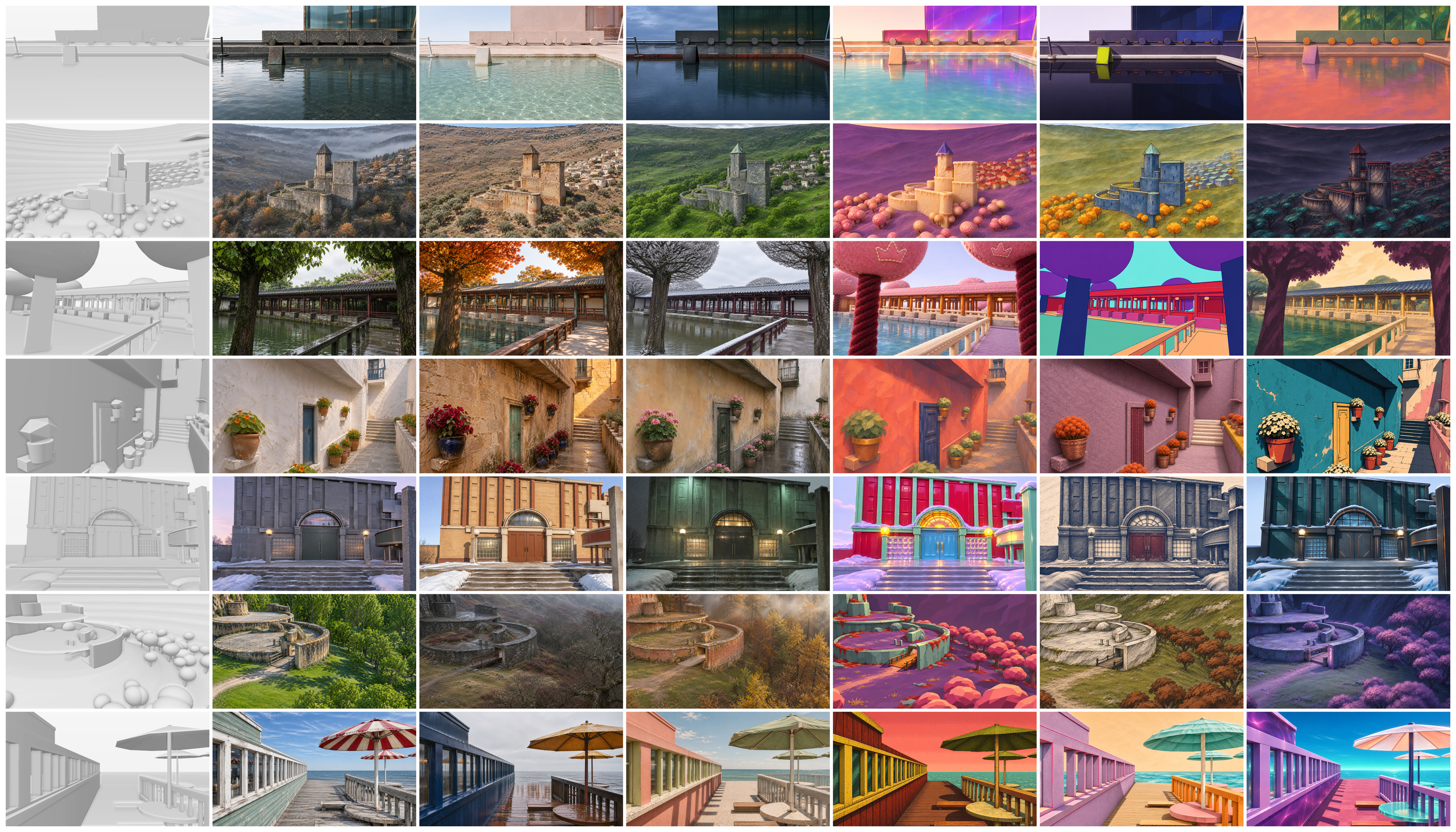}
\caption{\textbf{Diverse stylized visual synthesis over shared white-box geometry.} Each row pairs a matte-clay white-box view (left) with six geometry-aligned stylized renderings spanning three photorealistic appearances (columns 2--4) and three artistic or game-inspired styles (columns 5--7) across seven diverse scenes.}
\label{fig:showcase-stylized-render}
\end{figure}

In Figure~\ref{fig:showcase-stylized-render}, all seven scenes (waterside pavilions, hillside castles, garden corridors, stone alleys, theater facades, mountain terraces, and coastal boardwalks) keep the same building proportions, walkways, and spatial depth across all six styles while changing lighting, materials, and colors. The photorealistic views (columns 2--4) produce consistent shadows and stone textures, while the artistic and game-like views (columns 5--7) restyle the entire world cleanly without distorting the geometry.

\subsubsection{Fine-Grained Interactive Rendering}
\label{sec:showcase-finegrained}

Convincing interactive worlds need more than good-looking scenery: the renderer must also follow close-up hand and object motion accurately~\cite{wang2026handworldbench,tang2026impact}. Guided by white-box depth, surface normals, and scene memory, our Render World Model renders fine-grained interactions with accurate spatial alignment and smooth motion.

\begin{figure}[htbp]
\centering
\includegraphics[width=\linewidth]{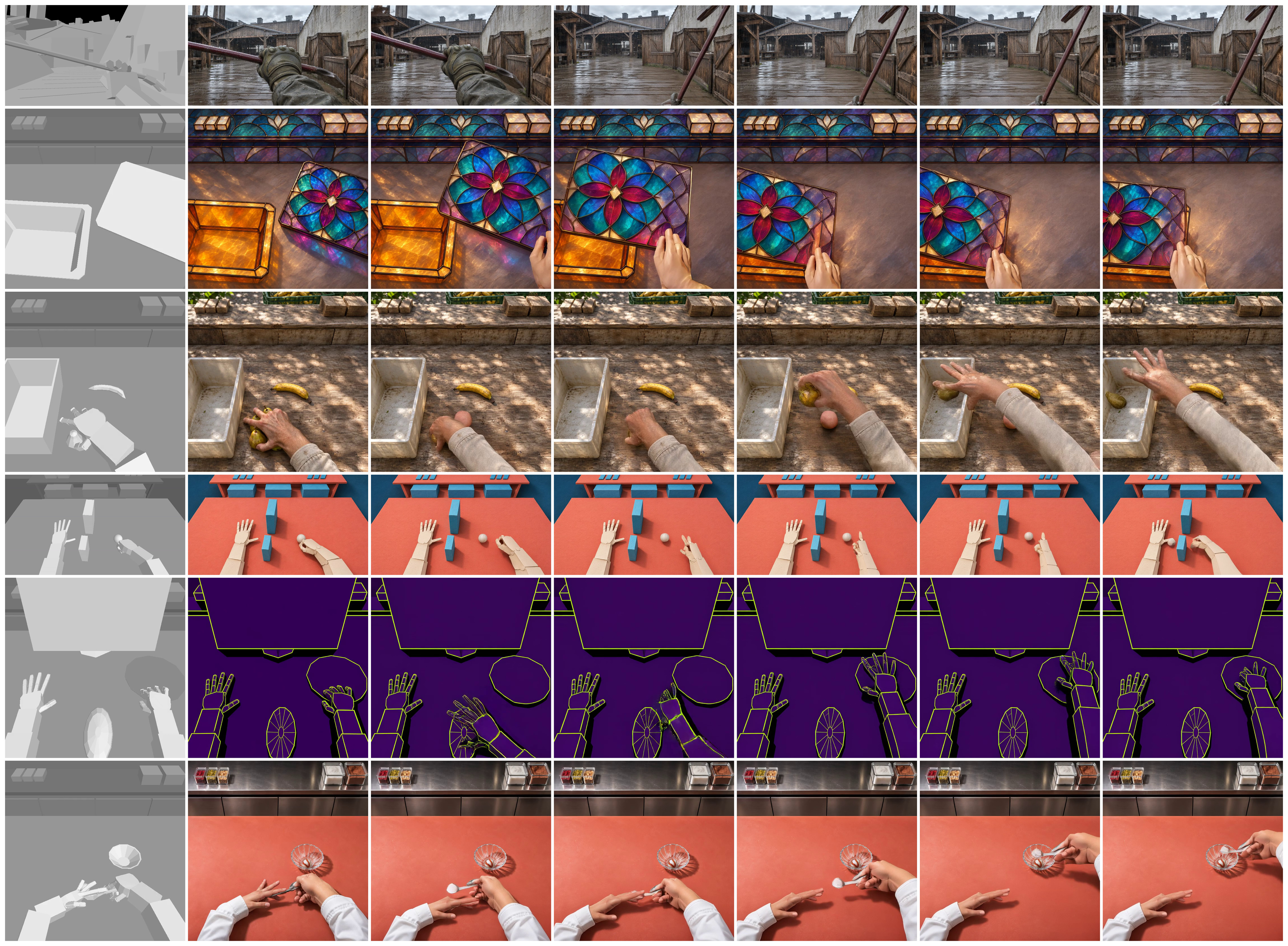}
\caption{\textbf{Fine-grained interactive rendering.} Each row shows the initial white-box view followed by six frames sampled at 16-frame intervals from a single rendered video. From top to bottom, the sequences show a crowbar swing, a lid moving over a box, a hand moving fruit toward a container, a ball being pushed through a gate, a hand operating a mouse, and a spoon moving toward a bowl of marbles.}
\label{fig:showcase-finegrained-render}
\end{figure}

In Figure~\ref{fig:showcase-finegrained-render}, the renderer tracks close-up contact and motion accurately across all six tasks. The crowbar swings smoothly without distorting the courtyard behind it, the box lid and handheld fruit stay aligned with the hand even under partial occlusion, and the tabletop scenes keep clear spacing as the ball rolls through the gate, the hand moves the mouse, and the spoon approaches the bowl of marbles.


\subsection{End-to-End Interactive Runtime Sessions}
\label{sec:showcase-e2e}

\begin{figure}[tbp]
\centering
\includegraphics[width=\linewidth]{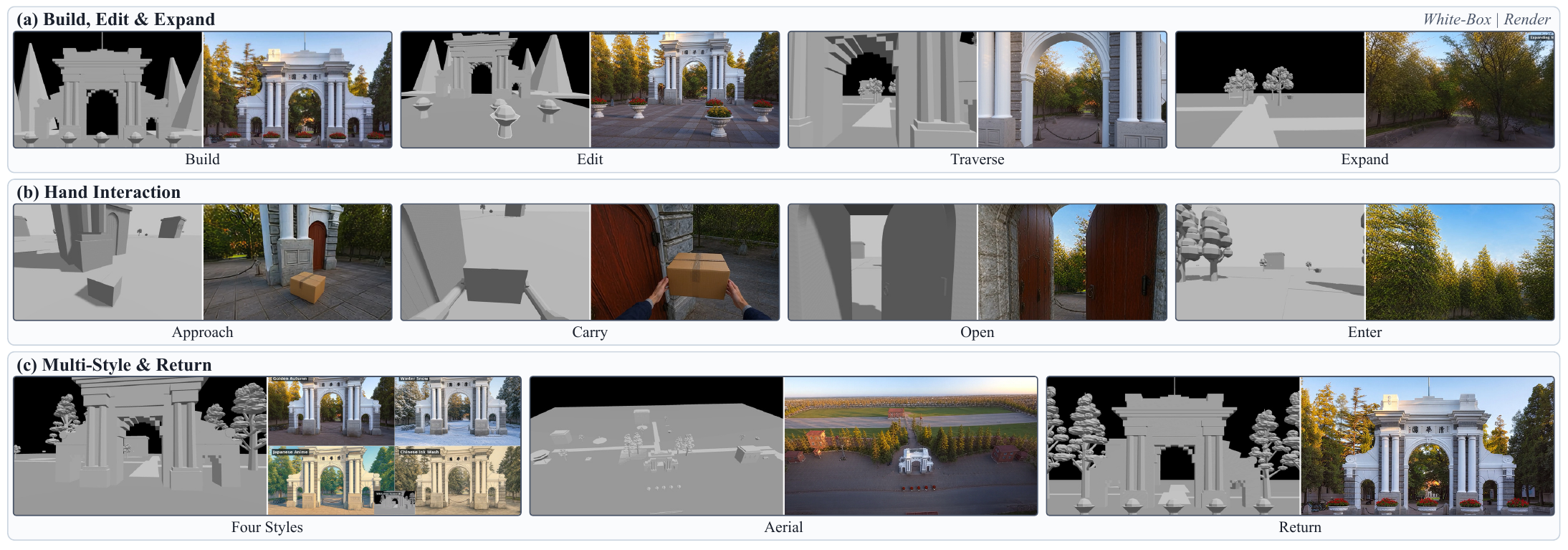}
\caption{\textbf{End-to-end interactive session starting from a single real-world photograph (Tsinghua Gate).} Each tile pairs the live matte-clay white-box view (left) with its matching neural render (right). \textbf{(a)~Build, Edit \& Expand:} Building the scene from one photo (\emph{Build}), editing the foreground planters live (\emph{Edit}), walking through the archway (\emph{Traverse}), and expanding the campus beyond the initial view (\emph{Expand}). \textbf{(b)~Hand Interaction:} First-person two-hand manipulation, moving from approaching the parcel and side door (\emph{Approach}) to picking up and carrying the parcel (\emph{Carry}), pushing open the hinged wooden door (\emph{Open}), and stepping into the expanded campus (\emph{Enter}). \textbf{(c)~Multi-Style \& Return:} One shared white-box camera driving four styles at once, namely Golden Autumn, Winter Snow, Japanese Anime, and Chinese Ink Wash (\emph{Four Styles}), followed by a high bird's-eye view (\emph{Aerial}) and a smooth return to the opening photograph (\emph{Return}).}
\label{fig:showcase-e2e-tsinghua}
\end{figure}

While Sections~\ref{sec:showcase-whitebox} and~\ref{sec:showcase-render} examine white-box geometry and neural rendering separately, Figure~\ref{fig:showcase-e2e-tsinghua} shows the full \textbf{WorldScape~3.0} pipeline running end-to-end in one continuous session starting from a single real-world photograph of Tsinghua Gate. Each panel places the live matte-clay white-box view (left) beside its matching neural video output (right), showing how 3D structure, physics, live editing, and visual rendering stay in sync throughout a long interaction.

In Figure~\ref{fig:showcase-e2e-tsinghua}(a), the system builds a walkable white-box archway from the opening photograph (\emph{Build}), and live edits move and change the foreground planters without pausing simulation (\emph{Edit}). Walking through the archway (\emph{Traverse}) smoothly expands the scene into tree-lined campus pathways beyond the initial view (\emph{Expand}). In Figure~\ref{fig:showcase-e2e-tsinghua}(b), the same white-box scene supports first-person two-hand parcel carrying (\emph{Approach}, \emph{Carry}) and opening a hinged side door (\emph{Open}, \emph{Enter}), keeping the rendered hands tightly aligned with the white-box contacts. Finally, Figure~\ref{fig:showcase-e2e-tsinghua}(c) shows style control and viewpoint consistency: one white-box camera path drives four visual styles simultaneously (\emph{Four Styles}), climbs smoothly to a high aerial view (\emph{Aerial}), and recovers the original photograph when returning to the starting spot (\emph{Return}).

\section{Conclusion}
\label{sec:conclusion}

We have presented \textbf{WorldScape~3.0}, a reality-grounded agentic world modeling framework that unifies open-ended multimodal scene construction, live physical interaction, and real-time photorealistic synthesis around a single evolving state. Built upon an executable, versioned, and extensible white-box \emph{Scene IR}, WorldScape~3.0 cleanly separates what a world \emph{is} and how it physically behaves from how it visually \emph{appears}. Starting from a single photograph, a monocular video, natural language, or any open-ended multimodal specification of an imagined world, our \emph{Agentic World Model} leverages foundation multimodal language models augmented with geometric perception and deterministic verification tools to construct, refine, and continuously expand physically grounded 3D worlds as participants explore. Once live, coordinated \emph{in-process interactive editing} enables versioned state updates, guarded natural-language control, on-the-fly structural articulation, embodied manipulation, and coherent visual re-anchoring without interrupting real-time physics or causal neural streaming.

To ground visual synthesis in both synthetic precision and real-world diversity, we built a multi-source reality-grounded data engine uniting automated 3D engine capture across dozens of environments (tens of millions of frames), frame-locked real-video-to-3D white-box reconstruction (contributing to a hundred-thousand-scale corpus), rigorous multimodal filtering, and evidence-grounded recaptioning. Trained on this unified geometric substrate, our geometry-conditioned \emph{Render World Model} is distilled into a few-step causal streaming renderer with adaptive KV-cache management, delivering real-time photorealistic generation exceeding $30\,\mathrm{FPS}$. Scaling from single-user exploration to persistent shared worlds, WorldScape~3.0 pairs a centralized authoritative simulation with parallel per-view neural rendering and a hierarchical structured memory that prevents cross-view appearance drift without view-entangled raw KV-cache sharing. Validated in an end-to-end streaming runtime across open-ended, unbounded-horizon multi-reference rollouts, interactive single-photograph worlds, and live editing sessions, WorldScape~3.0 establishes a practical foundation for interactive entertainment, digital content creation, and embodied AI.

\paragraph{Limitations and future directions.}
While WorldScape~3.0 offers a unified blueprint for open-ended interactive world modeling, several promising frontiers remain. First, our current white-box physics substrate primarily models rigid bodies, terrain heightfields, and articulated multibody mechanisms; extending the executable \emph{Scene IR} and canonical geometry stream to continuum mechanics---including deformable cloth, wind-driven foliage, granular materials, and coupled fluids---will substantially broaden physical expressiveness. Second, runtime information flow is intentionally asymmetric: white-box geometry strictly governs neural pixels, while visual observations write back semantic descriptions rather than fine-grained 3D topology. Closing a verified perceptual--geometric loop in which high-confidence multi-view neural details progressively refine coarse proxy geometry without compromising physical validity is an important next step. Finally, amortizing multi-participant rendering across dense agent populations via shared 3D-grounded feature representations, and training embodied navigation, manipulation, and collaborative planning policies directly inside WorldScape~3.0's reality-grounded worlds~\cite{zhao2026worldvln,su2026worldscapepolicy2,xu2026uniwam,zhu2026dreampulse,tang2026mawam,liu2026aimshort,liu2026criticjepa}, offer compelling pathways toward general-purpose world simulators.

\begingroup\small\setlength{\bibsep}{2pt}
\bibliography{references}
\endgroup

\clearpage
\appendix
\section{Prompt Design for Annotation and Interactive Rendering}
\label{app:caption-prompts}

\subsection{Annotating pedestrians on a cobblestone street}
\begingroup
\setlength{\parskip}{4pt}
\begingroup
\setlength{\parskip}{0pt}
\captionsetup{type=figure,skip=5pt,singlelinecheck=false,justification=justified}
\noindent\includegraphics[width=\linewidth]{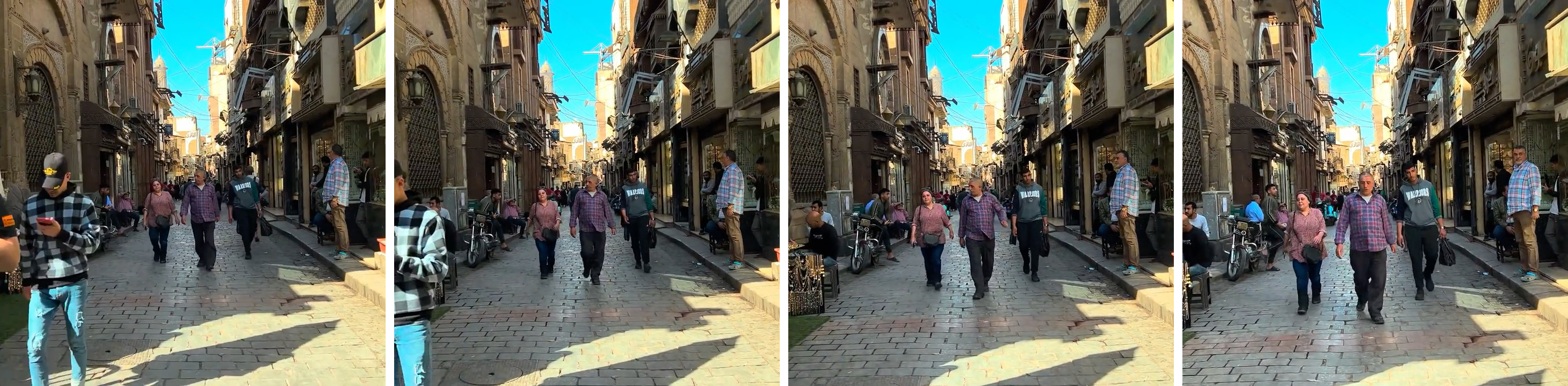}\par
\vspace{2pt}
{\footnotesize
\makebox[0.2459\linewidth][c]{0.000\,s}\hfill
\makebox[0.2459\linewidth][c]{0.334\,s}\hfill
\makebox[0.2459\linewidth][c]{0.667\,s}\hfill
\makebox[0.2459\linewidth][c]{1.335\,s}\par}
\caption{Four frames from an 81-frame street clip. The man in the checkered shirt leaves through the left edge. Three pedestrians approach along the cobblestones while the stone arch at the upper left stays in place.}
\label{fig:appendix-pedestrian-frames}
\endgroup

\smallskip
\textbf{Structured annotation.} The camera metadata records an eye-level shot in hard sunlight. The structured record below gives the name, actions, and location of each prominent element in the scene.

\begingroup
\setlength{\parskip}{0pt}
\begin{tcolorbox}[sharp corners,boxrule=0pt,boxsep=0pt,colback=black!3,colframe=black!3,
  left=8pt,right=8pt,top=6pt,bottom=6pt,before skip=4pt,after skip=4pt]
\fontsize{9}{11}\selectfont
\begin{verbatim}
[
  {"name": "Man in checkered shirt", "actions": [
    {"timestamp": "[0.000s-0.334s]", "action": "walks left and exits the frame"}],
   "location": "Left foreground, moving to the left edge."},
  {"name": "Group of three pedestrians", "actions": [
    {"timestamp": "[0.000s-1.335s]", "action": "walks toward the camera"}],
   "location": "Center of the street, moving from mid-ground to foreground."},
  {"name": "Man in grey hoodie", "actions": [
    {"timestamp": "[0.000s-1.335s]", "action": "walks toward the camera"},
    {"timestamp": "[0.000s-1.335s]", "action": "holds a black bag"}],
   "location": "Right side of the central group."},
  {"name": "Man in purple plaid shirt", "actions": [
    {"timestamp": "[0.000s-1.335s]", "action": "walks toward the camera"},
    {"timestamp": "[0.000s-1.335s]", "action": "holds hands with the woman"}],
   "location": "Center of the group."},
  {"name": "Woman in pink top", "actions": [
    {"timestamp": "[0.000s-1.335s]", "action": "walks toward the camera"},
    {"timestamp": "[0.000s-1.335s]", "action": "holds hands with the man"}],
   "location": "Left side of the central group."},
  {"name": "Street scene", "actions": [{"timestamp": "", "action": ""}],
   "location": "Background and sides of the frame."}
]
\end{verbatim}
\end{tcolorbox}
\endgroup

\textbf{Temporal review.} Comparing the dense and sparser frame samplings confirms that the group approaches a fixed camera throughout the clip. For the man's exit they give slightly different endpoints, $0.334$ and $0.417$\,s, as his shirt remains partially visible at the left edge of the second frame; the final caption therefore describes his exit without assigning a hard timestamp.

\textbf{Training caption.} The group's approach and the pair's handclasp each appear once.

\begin{list}{}{\setlength{\leftmargin}{1em}\setlength{\rightmargin}{1em}%
  \setlength{\topsep}{1pt}\setlength{\parsep}{0pt}\setlength{\itemsep}{0pt}}
\item[] \small ``A sunlit, narrow cobblestone street in a historic urban area. The man in the checkered shirt walks left and exits the frame. Three pedestrians walk steadily from the middle distance into the foreground, coming toward the camera. They include a woman in a pink top, a man in a purple plaid shirt, and a man in a grey hoodie. Other people are visible sitting or standing along the sides of the street. On the right of the group, the man in the grey hoodie holds a black bag. The man in the purple plaid shirt holds hands with the woman. The camera stays fixed.''
\end{list}
\endgroup

\clearpage
\subsection{Example prompts for real-video annotation}
The three prompts below illustrate the annotation passes in Section~\ref{sec:data-annotation}. For the street clip, the first pass follows the pedestrians, the second records their actions, and the third reviews when those actions are visible.

\begingroup
\definecolor{CaptionPromptPaper}{RGB}{238,244,248}
\begin{tcolorbox}[sharp corners,boxrule=0pt,boxsep=0pt,colback=CaptionPromptPaper,
  colframe=CaptionPromptPaper,left=11pt,right=11pt,top=10pt,bottom=10pt,
  before skip=4pt,after skip=6pt]
\setlength{\parskip}{0pt}
\textbf{Observation prompt}\par\smallskip
Read the frames in order. Describe the opening view and pick out the people or objects you can follow through the shot. Use a visible detail, such as a shirt or a bag, to tell similar subjects apart. Track each subject to the last frame in which it appears. Note who enters or leaves. Use a doorway, street edge, or other fixed feature to judge whether the camera moves. End with what remains in the final view.

\medskip
\textbf{Structured annotation prompt}\par\smallskip
Use the frames and your notes to return a JSON annotation in English. Give each subject a consistent name, record its starting position, and attach its actions to that name. If several people move together, record the group's common motion. In the individual entries, identify who carries an object or touches another person. Record camera movement in its own field. Check any details carried over from an earlier caption against the images.

\medskip
\textbf{Temporal review prompt}\par\smallskip
Review the proposed action on a sparser set of frames. Identify the earliest and latest samples that support it and describe what you see at each boundary. For an exit, look for the last sample in which the person is visible and the first in which they are out of frame. If a subject is already moving in the opening frame or still moving in the final frame, use that frame as the limit of the observation. Check camera motion separately and mark any endpoint the samples leave uncertain.
\end{tcolorbox}
\endgroup

\subsection{Online prompts for forward navigation}
In this example the user holds the forward control during an 81-frame rollout along a corridor. At each update the online prompt builder applies geometric motion-to-text rules to the active camera poses, projecting displacement onto the viewing axes and comparing successive headings (Section~\ref{sec:runtime-pipeline}).

\begingroup
\setlength{\parskip}{2pt}
\smallskip
\textbf{Moving straight.} The poses show forward displacement with a steady heading.\par
\hspace*{1em}\emph{``The camera advances down the corridor.''}\par

\medskip
\textbf{Turning right.} Forward displacement continues as the heading turns right.\par
\hspace*{1em}\emph{``The camera continues forward while turning right.''}\par

\medskip
\textbf{At the wall.} Displacement falls to zero with the wall centered in view.\par
\hspace*{1em}\emph{``A wall stands directly ahead.''}\par
\endgroup
\section{Video-to-White-Box Reconstruction}
\label{app:whitebox-conversion}

\paragraph{Camera registration and asset placement.}
For each video clip, source frames, keyframe point clouds, and per-frame camera parameters are aligned to a unified temporal and spatial reference frame so that geometric measurements, asset placement, trajectory estimation, and rendering share consistent coordinates. Between keyframes, camera centers are interpolated linearly and rotations via spherical linear interpolation. Before fusing observations across sources, library assets and external 3D detections are calibrated to the relative metric scale recovered by Pi3X~\cite{wang2026pi3}.

Reusable assets are stored as modular parts aligned at their ground contact point so they can be placed directly into a scene. Multiple instances share the same base geometry while allowing independent poses and movable parts (such as wheels or tree branches). Prominent foreground structures that shape occlusion boundaries are built in detail, while background elements draw from the asset library. When multiple clips share the same static location, the reconstructed background is reused directly for motion fitting.

\paragraph{Trajectory fitting.}
For each QD-3DT observation~\cite{hu2023qd3dt}, let $\mathbf{b}$ and $h$ denote the 3D box center and height in scene coordinates. Given the upward unit normal $\mathbf{n}$ of the support plane, the candidate ground contact point is $\mathbf{b}-(h/2)\mathbf{n}$. Projecting this point through the source camera and measuring its image-space displacement from the bottom midpoint of the 2D detection box provides a geometric residual to diagnose scale and registration errors prior to trajectory optimization. When motion is constrained along a known structural axis (such as an elevated railway track), viewing rays across sampled keyframes estimate longitudinal displacement along the axis, which is smoothed via low-order polynomial fitting with articulated carriages placed at fixed offsets.

\paragraph{Validation and export.}
Spatial verification evaluates full-resolution overlays using the source camera's intrinsics and pose to assess projected alignment, alongside auxiliary viewpoints to verify physical support and relative depth. Whenever a scene program is revised, affected views are re-verified before checking full-clip motion, while temporal verification inspects lower-resolution full-sequence previews to detect motion discontinuities or event timing errors between sampled keyframes. For a validated scene program, let $S_i$ denote the scene state at frame index $i$, with camera intrinsics $K_i$ and pose $T_i$. Export produces the synchronized sequence
\begin{equation}
\bigl[(I_i,\widehat I_i)\bigr]_{i=0}^{N-1},
\qquad \widehat I_i=\mathrm{Render}(S_i,K_i,T_i),
\label{eq:whitebox-pair}
\end{equation}
where $I_i$ is the source RGB frame and $N$ is the clip length, bundling the editable scene representation with its aligned white-box renders.

\paragraph{Production coverage.}
Table~\ref{tab:whitebox-production-counts} groups completed reconstructions by the source timeline used for registration, including both original clips and edited variants involving event sequences or static geometry modifications.

\begin{table}[htb]
\centering\small
\caption{Original and edited clips as shares of all completed white-box reconstructions.}
\label{tab:whitebox-production-counts}
\begin{tabular}{@{}lr@{}}
\toprule
Clip type & Share of completed reconstructions \\
\midrule
Original clip & 75.1\% \\
Edited version & 24.9\% \\
\bottomrule
\end{tabular}
\end{table}

For original clips, object tracks and sampled views identify subjects moving independently of the camera, whereas static clips share a single layout across frames. For edited variants, the scene layout is registered to the edited camera trajectory and subject motions are fitted prior to assigning event timing and visibility.

\paragraph{Scalability through reuse.}
Because clips are reconstructed independently, the pipeline scales naturally across parallel runs. Reusing library assets and previously built static layouts substantially reduces the time and effort needed to reconstruct each clip compared to building every scene from scratch.
\section{UE Capture Verification and Data Filtering}
\label{app:capture-filter-details}

\subsection{Checking geometry against the native view}
\label{app:ue-proxy-check}

A trajectory has two records of visibility. The native instance image identifies the components that contributed pixels to RGB, whereas the proxy depth and normal images describe the first simplified surface visible along each camera ray. A thin attachment can therefore contribute to the native silhouette while its pixels in the proxy view belong to a surface farther away. We inspect openings and moving boundaries because each exposes a different source of disagreement.

\begin{figure}[!htb]
\centering
\includegraphics[width=\linewidth]{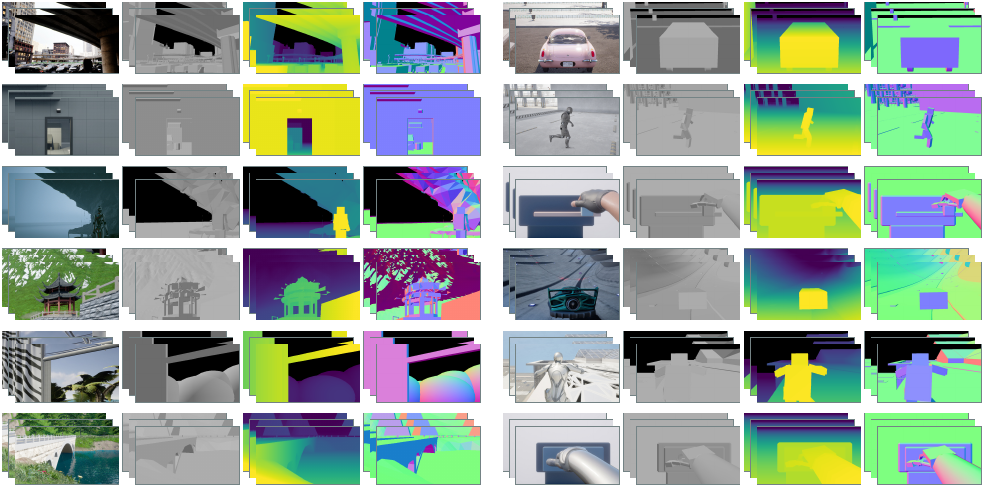}
\caption{\textbf{Openings and moving boundaries.} The left panel shows views through openings, including the space beneath an overpass and an open doorway. The right panel shows moving boundaries around vehicles, a runner, and a hand. Each stack shows the same view at 0.0, 0.5, and 1.0\,s from back to front. Within each panel, the columns show native RGB, clay shading, camera-axis depth, and surface normals from left to right. Yellow denotes near surfaces, purple denotes far surfaces, and black marks invalid or overflow depth.}
\label{fig:ue-proxy-details}
\end{figure}

Each crop in Figure~\ref{fig:ue-proxy-details} is aligned across all four rendered channels using synchronized camera and actor state records. In the racing example in the right panel, the vehicle and following camera translate together through a slight turn, keeping the car near the image center while highlighting the geometric difference between the detailed rear wing in the native view and the compact chassis in the proxy depth; comparing neighboring frames verifies that proxy poses remain temporally synchronized through motion.

For pixels with finite positive depth and a valid world-space unit normal $\mathbf n$, the neutral clay brightness before tone mapping is
\begin{equation}
L(\mathbf{n}) = \rho\Bigl(a + \sum_j w_j \max(0, \mathbf{n}\cdot \boldsymbol{\ell}_j)\Bigr).
\label{eq:data-clay}
\end{equation}
Here $\rho$ is the neutral albedo, $a>0$ is the ambient term, and $w_j$ and $\boldsymbol{\ell}_j$ are the weight and world-space direction of light $j$. We tone-map this value to grayscale and set invalid pixels to black. Because the calculation uses the same floating-point proxy samples as depth and normals, all three channels describe the same visible surface.

\subsection{Diagnosing geometry and recovering a recording}
\label{app:ue-recovery}

\paragraph{Localizing a missing surface.}
We inspect depth and normals together before interpreting a dark patch in the clay image. A valid normal and finite positive depth should yield positive clay brightness under the ambient term in Eq.~\eqref{eq:data-clay}. If a valid patch is black, we inspect the shading input and validity test. If a visible character has no corresponding foreground surface in any proxy channel, we inspect the proxy mesh, skeletal pose, and camera visibility settings. Because a background surface behind the character can itself carry valid depth, verification checks both pixel validity and the identity and position of the expected foreground surface.

\paragraph{Separating a physical stop from a capture failure.}
When a character pushes against a wall, we compare the control command with the resulting displacement and collision record. If the record confirms that the controlled character hit an obstacle and all rendered channels pass geometry checks, we keep the clip as a valid example of blocked motion rather than discarding it as a recording error. Collisions involving background pedestrians are tracked separately so they do not affect this check.

\paragraph{Ensuring complete recordings.}
Rendering and video encoding run in separate stages so every clip is checked for missing or out-of-order frames before being saved. If encoding is interrupted after simulation finishes, the saved frames are verified and re-encoded without re-running the physics or camera trajectory.

\end{document}